%% file: main.tex
\documentclass[10pt,twocolumn,letterpaper]{article}

\usepackage[pagenumbers]{cvpr} 

\input{preamble}

\definecolor{cvprblue}{rgb}{0.21,0.49,0.74}
\usepackage[pagebackref,breaklinks,colorlinks,allcolors=cvprblue]{hyperref}

\def\confName{CVPR}
\def\confYear{2027}

\title{Every Sign Counts: Human-in-the-Loop Mining \\ for Sign Spotting in News Videos}

\author{Sumit Chaturvedi$^{1}$ \quad Suvrat Chaturvedi$^2$ \quad Julie Dorsey$^1$ \vspace{0.2cm}\\
{\hspace{-5mm} $^1$ Yale University} \quad {\hspace{-1.5mm}$^2$ Longtail AI Foundation} }

\begin{document}
\maketitle
\input{sec/0_abstract}    
\input{sec/1_intro}
\input{sec/2_related_work}
\input{sec/3_method}

\input{sec/4_experiments}
\input{sec/5_limitations}
\input{sec/6_conclusion}
\input{sec/7_llm_usage}
{
    \small
    \bibliographystyle{ieeenat_fullname}
    \bibliography{main}
}

\input{sec/X_suppl}

\end{document}

%% file: preamble.tex
\usepackage{colortbl}
\definecolor{tabfirst}{rgb}{1, 0.7, 0.7}
\definecolor{tabsecond}{rgb}{1, 0.85, 0.7}
\definecolor{tabthird}{rgb}{1, 1, 0.7}
\newcommand{\tabfirst}{\cellcolor{tabfirst}}
\newcommand{\tabsecond}{\cellcolor{tabsecond}}
\newcommand{\tabthird}{\cellcolor{tabthird}}

\newcommand{\R}{\mathbb{R}}


%% file: sec/0_abstract.tex
    \begin{abstract}Progress in sign language translation has been driven by large corpora of subtitled continuous signing, most prominently for British Sign Language (BSL), where sign-spotting has further turned subtitles into sign-level annotations. Such co-articulated annotations, needed to train large-vocabulary sign recognition and shown to improve translation, do not exist for Indian Sign Language (ISL). We build the first, mining a subtitled news channel over several rounds. In each round, a backbone, initially pretrained on BSL, proposes candidate exemplars of every sign in a sign bank from subtitle cues, by similarity to its dictionary clip. An annotator verifies them, accepted ones join the sign's reference set, and the backbone is finetuned on them for the next round. This works as (i) the BSL backbone bootstraps the loop without any ISL training, and (ii) in-domain exemplars improve proposals. We collect ISL-5K, 33.5K verified exemplars over 5.5K signs, and release two benchmarks. ISL-Spot provides the first dense sign-level annotations of ISL, for sign-spotting, isolated recognition of co-articulated signs, continuous recognition, and gloss-to-English translation. ISL-Live is a set of isolated signs recorded in the wild. On ISL-Spot, adding the collected exemplars as references improves sign-spotting by +9.4 pp. We provide baselines and release data to stimulate future research. Project page: \href{https://vrroom.github.io/everysigncounts/}{\nolinkurl{vrroom.github.io/everysigncounts}}\end{abstract}

%% file: sec/1_intro.tex
\section{Introduction}
\label{sec:intro}

\input{figures/fig_teaser}

Indian Sign Language (ISL) is the visual-spatial language of Deaf communities across India~\cite{sinha_2018_gallaudet}. Automatic translation between ISL and spoken languages is important, with progress broadly limited by training data~\cite{bsl1k_2020_eccv, varol_2022_ijcv, momeni_2022_eccv}. While there has been tremendous progress in creating such datasets for British (BSL) and American sign languages (ASL) \cite{bobsl_2021_arxiv, youtubeasl_2023_neurips, youtubesl25_2025_iclr}, ISL significantly lags behind. In this paper, we present ISL-5K, a large-vocabulary, open-domain ISL corpus for sign-spotting.

Where large corpora exist, they come from subtitled video: sign language interpreted television for BSL~\cite{bsl1k_2020_eccv, bobsl_2021_arxiv} and web video for ASL and other languages~\cite{youtubeasl_2023_neurips, youtubesl25_2025_iclr}. Each pairs continuous signing with subtitles for the spoken audio, which makes such data cheap to collect at scale. The challenge is that subtitles provide \textit{weak} and \textit{noisy} supervision for translation: (i) the signing and the subtitles diverge, since signed and spoken grammar differ and the grammatical signs such as ``pointing'' have no matching subtitle word, (ii) the two are only partial translations of one another, e.g., signers often skip subtitle words~\cite{buehler_2009_cvpr} and (iii) interpreted signing is itself ``translationese'' diverging significantly from signing in the wild~\cite{desai_2024_signlang}. 

Translation models trained directly on this signal perform poorly~\cite{readandattend_2021_cvpr}. One could hope that scale would fix this, as it did for speech recognition~\cite{whisper_2023_icml}. But even the largest sign language corpora are only still a few thousand hours~\cite{bobsl_2021_arxiv, youtubesl25_2025_iclr}, a few orders of magnitude short in scale.

Thus, the challenge becomes one of extracting supervision from the available subtitles. In BSL, this weak signal is converted into sign-level supervision through sign-spotting, which localizes individual subtitle words in the approximately aligned signing~\cite{bsl1k_2020_eccv, wrl_2020_accv, varol_2022_ijcv}. The resulting annotations are sparse but reliable enough to train large-vocabulary isolated sign language recognition (ISLR) on co-articulated signs. The ISLR model then spots further signs to densify the annotations~\cite{momeni_2022_eccv}, enabling continuous sign language recognition (CSLR), for which it is itself a competitive baseline~\cite{cslr2_2024_arxiv}. Recognition in turn feeds translation: ISLR predictions serve as pseudo-glosses that improve translation when given as context~\cite{foundincontext_2025_cvpr} or used as pretraining data~\cite{foundinembeddings_2025_arxiv}. No such sign-level supervision exists for ISL, and providing it is the goal of this paper.

However, the BSL recipe does not transfer directly to ISL, as it starts from mouthing cues located by keyword spotters trained for English lip reading~\cite{pfister_2013_bmvc, bsl1k_2020_eccv}. ISL mouthing often follows the local spoken language and varies with region, discourse context, and the background of the signer. Many signers do not mouth at all~\cite{zeshan_2000_benjamins}. The signs themselves also vary by region, with several forms in use for the same concept~\cite{cislr_2022_emnlp, isign_2024_acl}.

Existing ISL datasets contain either isolated signs or sentence-level pairs without sign annotation. What is missing is a sign-level ISL corpus in which (a) each annotation is bound to the gloss of a dictionary entry, i.e., an English word or phrase together with its meaning, rather than to an English word alone, which may have homonyms (e.g., ``March'' in \cref{fig:gloss_tokens}b), (b) the regional forms of a sign are covered rather than a single standard, (c) the signs are co-articulated, i.e., annotated in continuous signing rather than in isolation, and (d) both the annotations and the vocabulary are large. We build ISL-5K and ISL-Spot from ISH News~\cite{ishnews_2026_web}, a daily ISL news service whose videos pair continuous signing by Deaf presenters or interpreters with subtitles written for the signed video. ISL-5K is a sparse set of sign-spotting annotations and ISL-Spot is dense. In both, an annotation consists of a sign from the ISLRTC dictionary~\cite{isldictionary_2021_islrtc}, a video, and the location of that sign in the video if it occurs. Every location is verified manually.

Without mouthing cues, we reduce the annotation burden for ISL-5K with Video Swin~\cite{videoswin_2022_cvpr} pretrained on BOBSL~\cite{bobsl_2021_arxiv, transpeller_2022_bmvc} that proposes candidates for each dictionary sign by similarity to its dictionary clip~\cite{pfister_2014_eccv, jiang_2021_fg, wrl_2020_accv}. An annotator sees the top five candidates beside the dictionary clip and accepts those that sign the same concept. We run five rounds, finetuning the model after each on the exemplars verified so far, and collect roughly 30.8K exemplars over a vocabulary of 4.5K signs. For signs whose dictionary clip is an unreliable query, an extra round has the annotator watch videos and mark where the sign occurs directly. This adds 2.8K exemplars and increases vocabulary by 1K. For ISL-Spot, the annotator manually goes through a video and marks every sign, as in CSLR-Test~\cite{cslr2_2024_arxiv}.

We train on ISL-5K and benchmark on ISL-Spot and on ISL-Live, isolated signs recorded in the wild with our desktop and mobile apps. Beyond sign-spotting, the data supports continuous recognition and Text2Gloss (\cref{sec:experiments}), both steps towards ISL translation. In summary, we contribute:

\begin{itemize}
  \item ISL-5K, the first large-vocabulary, open-domain sign-spotting dataset for ISL, with 33.5K human-verified instances of 5.5K dictionary signs.
  \item A data pipeline with human-in-the-loop mining, bootstrapped by a backbone pretrained on BSL, and improved by adding verified exemplars, that is practical and scalable for a low-resource language.
  \item Release of ISL-Spot and ISL-Live, benchmarks for spotting, isolated and continuous recognition and gloss translation along with strong baselines.
\end{itemize}

%% file: figures/fig_teaser.tex
\begin{figure}[t]
\centering
\includegraphics[width=\linewidth]{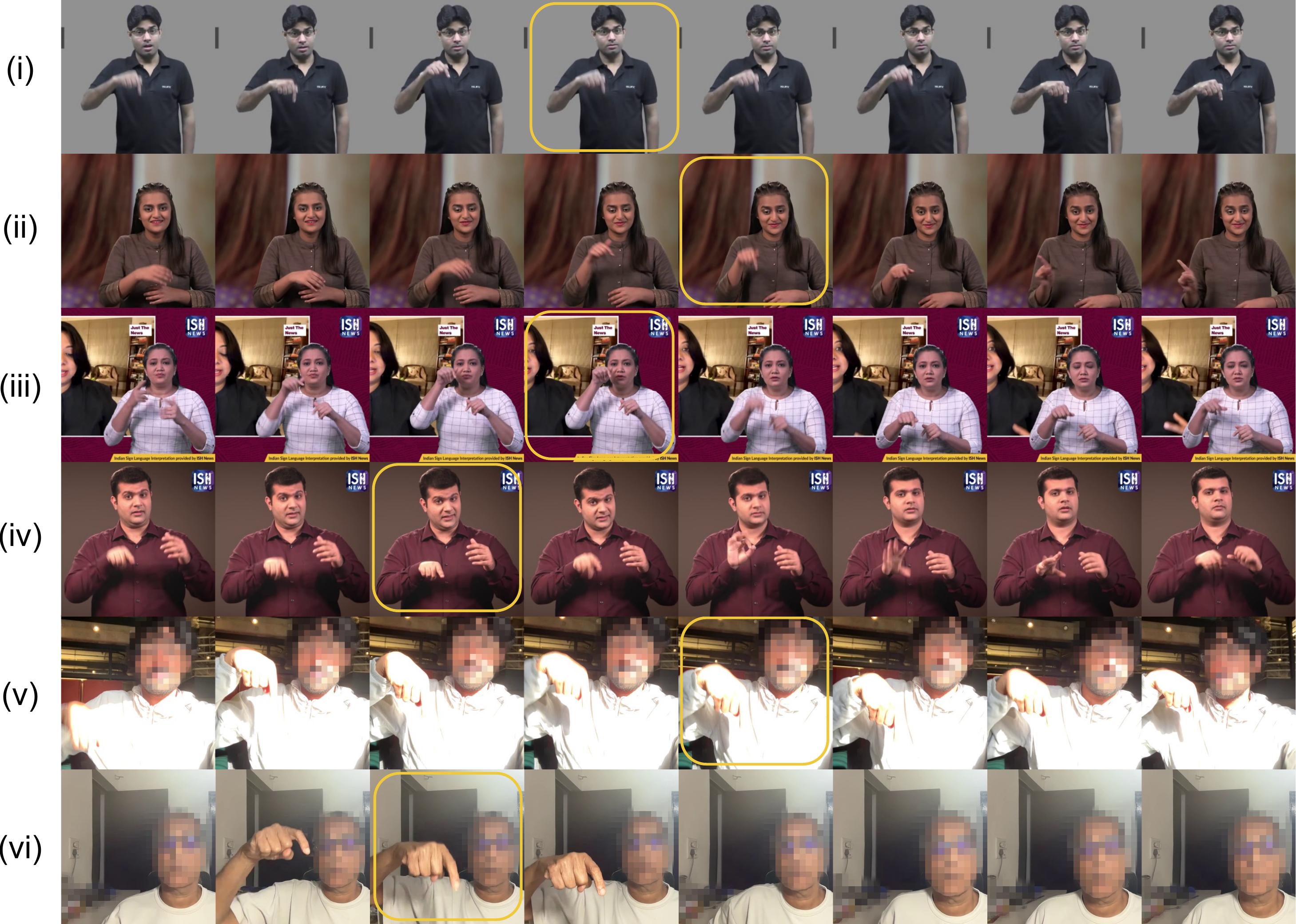}
\caption{\textbf{Every Sign Counts.} Six clips of ``today''. (i) is the dictionary clip, (ii)--(iv) are from ISL-5K, built from human-in-the-loop mining with sign-spotting, and (v)--(vi) are from ISL-Live. Yellow marks a representative frame in each row. In continuous signing, e.g., (ii)--(iv), the handshape varies, as do the location and position of the non-dominant hand. Mobile-captured ISL-Live covers real-world conditions, such as (v) direct sunlight, where the hand blends into the background, and (vi) a low-quality camera. Robust translation has to cover these variations, and we provide the data to train and benchmark such systems.}
\label{fig:teaser}
\end{figure}

%% file: sec/2_related_work.tex
\section{Related Work}
\label{sec:related_work}
\input{tables/tab_datasets}

\subsection{Building Sign Language Corpora}

Several corpora have been proposed for sign languages, including German~\cite{phoenix2014_2015_cviu, phoenix2014t_2018_cvpr}, American~\cite{asllvd_2008_cvprw, msasl_2019_bmvc, wlasl_2020_wacv, how2sign_2021_cvpr, youtubeasl_2023_neurips, aslcitizen_2023_neurips}, Chinese~\cite{csldaily_2021_cvpr} and British~\cite{bsl1k_2020_eccv, bobsl_2021_arxiv} sign languages, and even multilingual datasets~\cite{youtubesl25_2025_iclr}. There has been a flurry of recent activity on Indian sign language~\cite{sinha_2018_gallaudet}, with datasets for isolated recognition~\cite{include_2020_acmmm, cislr_2022_emnlp, hwgat_2025_paa}, translation~\cite{isltranslate_2023_acl, isign_2024_acl, ishnews_2026_scirep}, sign presence~\cite{isign_2024_acl, johnny_2025_wslp} and fingerspelling~\cite{islfingerspelling_2025_wslp}, but its resources remain scarce by comparison.

Recognizing signs in continuous signing needs labels that (i) mark individual signs in time, (ii) cover a large vocabulary and (iii) come from co-articulated signing. Existing ISL datasets lack at least one of these. Translation datasets~\cite{isltranslate_2023_acl, isign_2024_acl, ishnews_2026_scirep} have continuous signing but pair each clip with an English sentence, and do not ascribe meaning to individual signs. Fingerspelling datasets~\cite{islfingerspelling_2025_wslp} are timed and co-articulated but limit the vocabulary to alphanumerics. Finally, isolated datasets~\cite{include_2020_acmmm, cislr_2022_emnlp, hwgat_2025_paa} associate each clip with a word, but the clip is an isolated sign that looks different from its co-articulated form.

To build a dataset that meets these requirements, we take the approach of BSL-1K and its successors~\cite{bsl1k_2020_eccv, bobsl_2021_arxiv, momeni_2022_eccv}. These works share a common strategy: the subtitles of broadcast footage pick a window, a sign is spotted within the window automatically, and a sample of the spottings is then verified by hand. In contrast, we verify every exemplar we mine, over several human-in-the-loop rounds. This gives us a dataset over co-articulated signs over a large vocabulary.

\subsection{Spotting from continuous signs}

Sign-spotting aims to answer whether and where a sign occurs in continuous signing. Pioneering works~\cite{buehler_2009_cvpr, cooper_2009_cvpr} used subtitled TV broadcasts as supervision, treating the subtitle as a noisy cue for localizing signs. Subsequent work extended this, but stayed limited to a small, fixed vocabulary~\cite{ong_2014_cvpr, signspottingchallenge_2022_eccvw, hsi3d_2022_eccvw, halbout_2026_lrecw}.

Recent work has scaled the vocabulary and the density of annotation through mouthing cues~\cite{pfister_2013_bmvc, bsl1k_2020_eccv}, dictionary-based lookup~\cite{wrl_2020_accv, varol_2022_ijcv, jiang_2021_fg}, in-domain exemplars~\cite{pfister_2014_eccv, momeni_2022_eccv} and via learned attention maps of translation models~\cite{readandattend_2021_cvpr}.

In relation to these works, our pipeline makes the following choices. Mouthing cues localize a sign through a keyword spotter trained for lip reading in the spoken language. In ISL, mouthing is unreliably present, and even when present it may follow a word in one of several spoken languages~\cite{zeshan_2000_benjamins}. We therefore start from dictionary-based lookup. Earlier works note a domain gap between a dictionary sign and the same sign in continuous signing~\cite{farhadi_2007_cvpr, varol_2022_ijcv, signmatch_2026_arxiv}. We close it with in-domain exemplars~\cite{pfister_2014_eccv, momeni_2022_eccv}, instances of the sign mined from the target corpus and manually verified, as we find that sign-spotting improves monotonically with them. Moreover, to overcome variations in signing, where the sign used on air differs from the dictionary form, we add a manual pass: for each dictionary sign with no in-domain exemplar, a person watches subtitle cues and marks the sign directly.

\subsection{Query Expansion}

Spotting a sign from a dictionary clip is retrieval by example, a setting that also arises elsewhere, e.g., for words in medieval manuscripts~\cite{pintus_2015_digitalheritage}. A common way to improve such retrieval is query expansion, which has been applied to text~\cite{salton_1990_jasis, buckley_1994_trec}, images~\cite{totalrecall_2007_iccv, arandjelovic_2012_cvpr, radenovic_2019_tpami}, sketches~\cite{lin_2013_iccv} and video~\cite{wang_2022_eccv}. A query can be expanded with synthetic data, e.g., pseudo-documents generated by an LLM~\cite{query2doc_2023_emnlp}, or with the results of an initial retrieval. The latter is only as good as the results it expands with, since a false positive pulls the expanded query away from its target. Methods therefore rely on verification procedures to filter false positives out, e.g., by checking that the local features of the query and the result are geometrically consistent~\cite{totalrecall_2007_iccv, totalrecall2_2011_cvpr}.

For ISL, neither route is readily available. No automatic verifier exists, since deciding whether a window contains a given sign requires fine-grained video understanding, which remains challenging. Synthetic variations of a dictionary sign risk introducing erroneous signs into data that others might build upon. We therefore verify every exemplar manually. Similar to~\cite{radenovic_2019_tpami}, we then train a weight-shared encoder to distinguish matching from non-matching pairs. To combine several exemplars of a sign, we simply average their scores, rather than learn an aggregation as in~\cite{wang_2022_eccv}.

%% file: tables/tab_datasets.tex
\providecommand{\cmark}{\checkmark}
\providecommand{\xmark}{$\times$}
\begin{table}[t]
\centering
\scriptsize
\setlength{\tabcolsep}{1.5pt}
\begin{tabular}{@{}l l ccc c r r l@{}}
  \toprule
  Dataset & Lang & Co-art. & Sign & Timed & Verified & Vocab & \#Annos & Source \\
  \midrule
  \textcolor{darkgray}{Phoenix14~\cite{phoenix2014_2015_cviu}} & \textcolor{darkgray}{DGS} & \textcolor{darkgray}{\cmark} & \textcolor{darkgray}{\cmark} & \textcolor{darkgray}{\xmark} & \textcolor{darkgray}{\cmark} & \textcolor{darkgray}{1,081} & \textcolor{darkgray}{78.3K} & \textcolor{darkgray}{TV} \\
  \textcolor{darkgray}{Phoenix14T~\cite{phoenix2014t_2018_cvpr}} & \textcolor{darkgray}{DGS} & \textcolor{darkgray}{\cmark} & \textcolor{darkgray}{\cmark} & \textcolor{darkgray}{\xmark} & \textcolor{darkgray}{\cmark} & \textcolor{darkgray}{1,066} & \textcolor{darkgray}{75.8K} & \textcolor{darkgray}{TV} \\
  \textcolor{darkgray}{How2Sign~\cite{how2sign_2021_cvpr}} & \textcolor{darkgray}{ASL} & \textcolor{darkgray}{\cmark} & \textcolor{darkgray}{\xmark} & \textcolor{darkgray}{-} & \textcolor{darkgray}{-} & \textcolor{darkgray}{-} & \textcolor{darkgray}{-} & \textcolor{darkgray}{Lab} \\
  \textcolor{darkgray}{CSL-Daily~\cite{csldaily_2021_cvpr}} & \textcolor{darkgray}{CSL} & \textcolor{darkgray}{\cmark} & \textcolor{darkgray}{\cmark} & \textcolor{darkgray}{\xmark} & \textcolor{darkgray}{\cmark} & \textcolor{darkgray}{2,000} & \textcolor{darkgray}{151K} & \textcolor{darkgray}{Lab} \\
  \textcolor{darkgray}{BOBSL~\cite{bobsl_2021_arxiv}} & \textcolor{darkgray}{BSL} & \textcolor{darkgray}{\cmark} & \textcolor{darkgray}{\cmark} & \textcolor{darkgray}{\cmark} & \textcolor{darkgray}{\xmark} & \textcolor{darkgray}{2,281} & \textcolor{darkgray}{452K} & \textcolor{darkgray}{TV} \\
  \textcolor{darkgray}{ASL Citizen~\cite{aslcitizen_2023_neurips}} & \textcolor{darkgray}{ASL} & \textcolor{darkgray}{\xmark} & \textcolor{darkgray}{\cmark} & \textcolor{darkgray}{-} & \textcolor{darkgray}{-} & \textcolor{darkgray}{2,731} & \textcolor{darkgray}{83.4K} & \textcolor{darkgray}{Crowd} \\
  \textcolor{darkgray}{YouTube-SL-25~\cite{youtubesl25_2025_iclr}} & \textcolor{darkgray}{Mult.} & \textcolor{darkgray}{\cmark} & \textcolor{darkgray}{\xmark} & \textcolor{darkgray}{-} & \textcolor{darkgray}{-} & \textcolor{darkgray}{-} & \textcolor{darkgray}{-} & \textcolor{darkgray}{Web} \\
  \midrule
  INCLUDE~\cite{include_2020_acmmm} & ISL & \xmark & \cmark & - & - & 263 & 4.3K & Lab \\
  ISL-CSLTR~\cite{islcsltr_2021_mendeley} & ISL & \cmark & \cmark & \xmark & - & 170 & 2.4K & Lab \\
  ISLTranslate~\cite{isltranslate_2023_acl} & ISL & \cmark & \xmark & - & - & - & - & Web \\
  iSign~\cite{isign_2024_acl} & ISL & \cmark & \xmark & - & - & - & - & Web \\
  FDMSE-ISL~\cite{hwgat_2025_paa} & ISL & \xmark & \cmark & - & - & 2,002 & 40.0K & Lab \\
  \midrule
  ISL-Live & ISL & \xmark & \cmark & - & \cmark & 311 & 1.3K & Crowd \\
  ISL-5K & ISL & \cmark & \cmark & \cmark & \cmark & 5,560 & 33.5K & Web \\
  ISL-Spot & ISL & \cmark & \cmark & \cmark & \cmark & 1,144 & 13.8K & Web \\
  \bottomrule
\end{tabular}
\caption{\textbf{Sign language datasets.} In contrast to existing ISL datasets, we provide co-articulated signing (Co-art.) with sign-level annotations (Sign) that are timestamped (Timed) and human-verified (Verified), with larger vocabulary and annotation count.}
\label{tab:datasets}
\end{table}

%% file: sec/3_method.tex
\section{Human-in-the-Loop Sign Mining}
\label{sec:data_pipeline}

\input{figures/fig_mining_loop}

To collect labeled signs in continuous signing while keeping the annotation burden low, we build a pipeline that takes two inputs: subtitled news videos and a dictionary with one clip per sign. The pipeline outputs verified pairs: a dictionary sign and the 16 frames of a news video where an annotator confirmed its occurrence.

The pipeline proceeds in two stages: proposal (\cref{subsec:proposal}), in which a model proposes windows likely to contain a given sign, and verification (\cref{subsec:verification}), in which an annotator accepts or rejects each proposal. We iterate the two stages,
retraining the model between rounds (\cref{subsec:loops}).
    
\subsection{Candidate Proposal}
\label{subsec:proposal}
  
We generate candidates from subtitle cues. For a dictionary entry $q$, we consider the cues containing its word/phrase or its synonyms. A cue is kept if an LLM judges the word used in the entry's sense, given the meaning and the subtitle.

Let $\Phi: \R^{16 \times H\times W \times 3} \rightarrow \R^{768}$ be an encoder mapping a 16-frame video clip to a feature vector and let $R_q = \{D_q\} \cup E_q$ be the reference set of entry $q$, with $D_q$ as the dictionary clip and $E_q$ as the verified set of in-domain exemplars. We slide a 16-frame window $w_i$ over the cue (roughly 500 frames) at stride 1 and score it using:

\begin{equation}
    f(w_i, q) = \frac{1}{|R_q|} \sum_{v \in R_q} d(\Phi(w_i), \Phi(v))
\end{equation}
where $d(\cdot, \cdot)$ measures dissimilarity between clips, which we learn in each mining round. Per cue, we keep the three lowest-scoring windows that do not overlap. Each kept window is saved with 10 frames of context on either side, so the annotator judges a 36-frame clip. 

\subsection{Manual In-Domain Exemplar Verification}
\label{subsec:verification}

\input{figures/fig_gloss_tokens}

We show each candidate to an annotator alongside the dictionary clip, the word, and its meaning. The annotator accepts the candidate if it contains a sign for the word in that meaning, and rejects it otherwise. To aid judgment, we provide an option to view the surrounding clip from which the candidate was drawn, and its subtitle.

We bind a co-articulated sign to a dictionary entry by the meaning the sign carries, not by the recorded word alone. Hence, homonyms resolve to separate entries, e.g., ``march'' (month) vs. ``march'' (verb). Regional variants of a sign or signs of a synonym (that have no entry of their own) carry one meaning and resolve to one entry. 

This rule does not neatly settle every case. The presenter may fingerspell a word, e.g., ``beetroot'' in which case we bind the fingerspelling to the entry. Signs can also be polysemous: the sign recorded under ``airplane'' is also used for ``airport''. We bind it to ``airport'' when that is the meaning carried. Finally, a compound sign may appear in a candidate with only one of its parts. For example, the sign for ``telescope'' shares a part (that depicts a lens) with the sign for ``camera'', and a candidate may show only this shared part. We bind the part to the appropriate entry for the compound.

\subsection{Iterating Proposal and Verification}
\label{subsec:loops}

\input{tables/tab_round_stats}

Each round proposes candidates with the current reference sets $R_q$ and dissimilarity $d(\cdot, \cdot)$, and the verified ones update both for the next round. In the first round, $R_q = \{D_q\}$ and $d$ is cosine distance between features of the BOBSL-pretrained Video Swin. After each round, the accepted candidates of entry $q$ join its reference set $R_q$, and we retrain the dissimilarity measure $d(\cdot, \cdot)$ on all pairs verified so far. We run five such rounds, the first three over 1.7K dictionary entries and the last two over 5.5K.

\input{tables/tab_islspot_scaling}
To retrain $d(\cdot, \cdot)$, we use both accepted and rejected candidates, posing a binary classification task where given a window $w$ and a reference $v \in R_q$ of entry $q$, we predict whether the annotator accepted $w$ for $q$. We write $p(w, v)$ for the acceptance probability and $d(w, v) = 1 - p(w, v)$.

We parametrize $p$ with an MLP head on the encoder features which, following~\cite{sbert_2019_emnlp}, takes the concatenation $[\Phi(w), \Phi(v), |\Phi(w)-\Phi(v)|, \Phi(w) \odot \Phi(v)]$. We train with binary cross-entropy. Positive and negative sampling and data augmentations are described in the supplementary.

Even after five rounds, some entries have no accepted candidate. For these, we run a final round without proposals. The annotator watches up to five subtitle cues containing the entry's word and directly marks the instant at which the sign is produced. See \cref{tab:round_stats} for the yield of each round.

\textbf{Implementation Details}
\label{subsec:implementation_details} After each round, we drop proposals that overlap a candidate from any earlier round. We localize the signer with pose estimation~\cite{rtmpose_2023_arxiv}, picking the signer based on heuristics on hand movement, then crop a square box around them and resize it to 256 px. The settings of each round are listed in the supplementary. 

We train with Adam~\cite{adam_2015_iclr} at a learning rate of $10^{-4}$, finetuning the encoder $\Phi$ jointly with the head, for 4{,}000 steps with a batch size of 32 and label smoothing of 0.2.

\section{ISL-Spot: A benchmark for Sign-Spotting}

We build ISL-Spot, a benchmark for sign-spotting in continuous ISL signing. It has 23 held-out ISH News videos (2.57 hours), signed by Deaf presenters and interpreters. 

\input{tables/tab_effect_phase6}
Following the dense sign-level annotation of CSLR-Test~\cite{cslr2_2024_arxiv}, we timestamp every sign in the video with a gloss token. \cref{fig:islspot} illustrates the annotations for a subtitle unit. Gloss tokens are either bound to dictionary signs \cite{isldictionary_2021_islrtc} or refer to non-lexical signs such as pointing as in~\cite{cslr2_2024_arxiv}, along with additional signs for naming and a past indicator. Fingerspelled words are annotated letter by letter, with each letter bound to its dictionary sign.   

Since there is no universally accepted writing system for sign languages \cite{filhol_2020_lrecw, pizzuto_2001_sll, johnston_2008_paclic}, we follow the approach of \cite{cslr2_2024_arxiv} and depart from it in one respect. Instead of labeling a sign with an English word taken from the surrounding subtitle, we bind it to the dictionary entry with the same meaning. For example, if ``vigilant'' occurs in the subtitle, but the presenter signs ``careful'' according to the dictionary, we bind to ``careful'' instead. Every marked sign thus has a reference set $R_q$ for sign-spotting.

We annotate the data via a two-pass workflow in a custom web interface. In the first pass, the annotator watches the video and accumulates a palette of gloss tokens, binding each to a dictionary entry where one exists. In the second pass, the palette is frozen and the annotator timestamps each sign by clicking its chip as the sign is produced. Because signs are co-articulated with fuzzy segment boundaries, we record a single instant anywhere within the articulation instead of a segment. This additionally reduces labeling effort. Since articulations can last as few as 4 frames, we reduce playback to 0.25x by default. In total we collect 13{,}808 timestamped gloss tokens over 1{,}036 dictionary signs. The annotators' background, compensation, further statistics and details on the interface are in the supplementary. We release the dataset on our project page.

\input{figures/fig_isl_spot}

%% file: figures/fig_mining_loop.tex
\begin{figure*}[t]
\centering
\includegraphics[width=\textwidth]{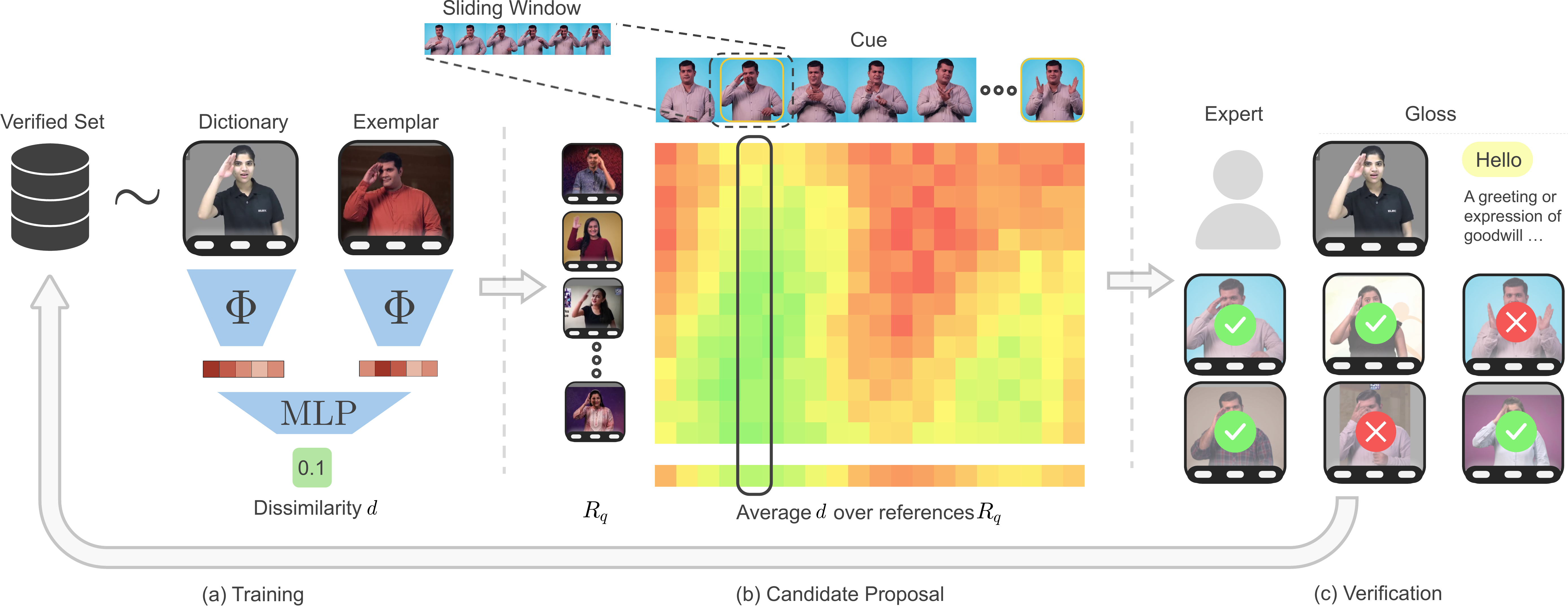}
\caption{\textbf{Human-in-the-loop sign mining.} Illustrated on the sign for ``hello''. In each round, we (a) sample pairs of accepted exemplars and rejected candidates from our corpus and learn a \textit{dissimilarity} with a binary cross-entropy loss, (b) slide a window over a subtitle cue, average its dissimilarity over all references, and take the top-3 windows as candidates (highlighted in yellow), and (c) have an expert annotator accept or reject each candidate against its gloss, represented as a reference dictionary sign, its meaning and closest English word.}
\label{fig:mining_loop}
\end{figure*}

%% file: figures/fig_gloss_tokens.tex
\begin{figure}[t]
\centering
\includegraphics[width=\linewidth]{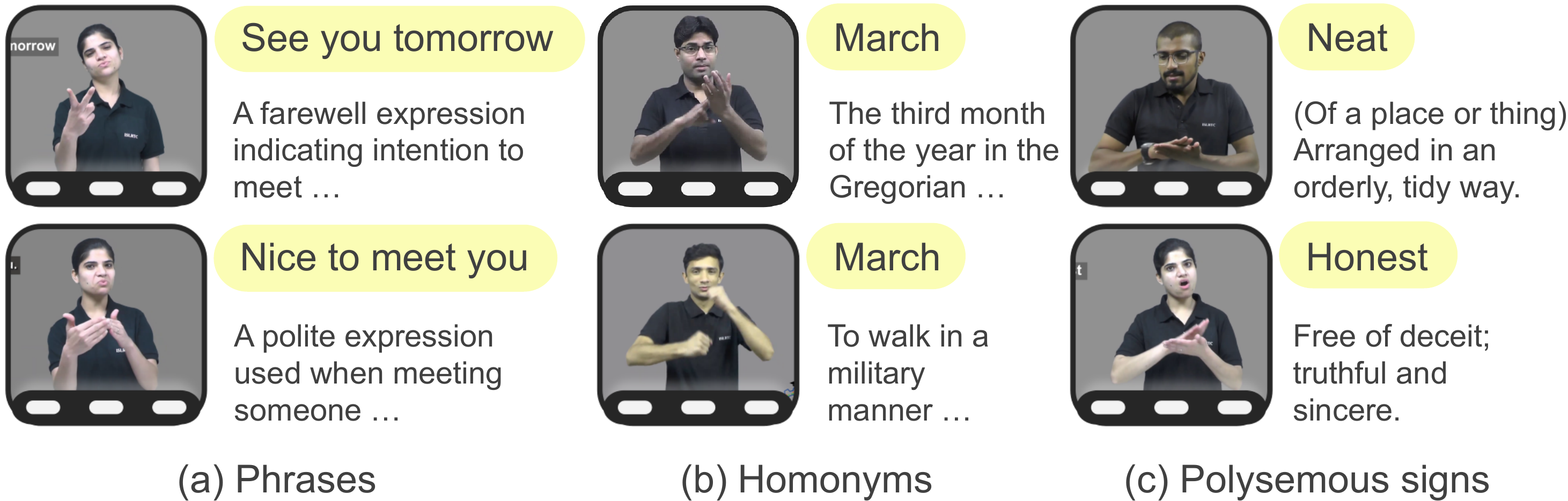}
\caption{\textbf{ISL Gloss.} We associate each sign with an English word/phrase (and meaning), referred to as Gloss, rather than with the English word alone. This lets us handle (a) phrases, (b) homonyms (c) polysemous signs, those with several meanings.}
\label{fig:gloss_tokens}
\end{figure}

%% file: tables/tab_round_stats.tex
\begin{table}[t]
\centering
\scriptsize
\setlength{\tabcolsep}{4pt}
\begin{tabular}{@{}l ccc|cc|c@{}}
  \toprule
  Round & 1 & 2 & 3 & 4 & 5 & 6 \\
  \midrule
  Dictionary entries & 1,680 & 1,680 & 1,680 & 5,422 & 5,535 & 1,044 \\
  Verified exemplars & 2,073 & 3,295 & 3,876 & 9,827 & 11,705 & 2,758 \\
  Signs with an exemplar (\%) & 15.3 & 21.6 & 25.0 & 67.5 & 78.5 & 96.6 \\
  Accept rate (\%) & 24.7 & 39.2 & 46.4 & 37.6 & 45.2 & -- \\
  \bottomrule
\end{tabular}
\caption{\textbf{Annotation Round Statistics.} We show statistics for the six annotation rounds. The first three rounds use a smaller subset of the dictionary with 1.7K signs, which we later expand to 5.5K. Within each group of rounds, accept rate increases due to our mining loop. The last round specifically targets signs with no exemplars yet, improving sign coverage through manual spotting.}
\label{tab:round_stats}
\end{table}

%% file: tables/tab_islspot_scaling.tex
\providecommand{\cmark}{\checkmark}
\providecommand{\xmark}{$\times$}
\begin{table}[t]
\centering
\scriptsize
\setlength{\tabcolsep}{6pt}
\begin{tabular}{@{}l cc ccccc@{}}
  \toprule
  & & & \multicolumn{5}{c}{Dataset Scaling, Recall@1~$\uparrow$} \\
  \cmidrule(lr){4-8}
  Backbone & FT & CE & 0\% & 10\% & 20\% & 40\% & 100\% \\
  \midrule
  SignRep~\cite{signrep_2025_iccv} & \xmark & \xmark & \tabsecond 0.447 & -- & -- & -- & -- \\
  & \xmark & \cmark & -- & 0.488 & 0.506 & 0.526 & 0.551 \\
  & \cmark & \xmark & -- & 0.492 & 0.513 & 0.523 & 0.537 \\
  & \cmark & \cmark & -- & 0.510 & 0.549 & 0.581 & 0.598 \\
  \midrule
  Video Swin~\cite{transpeller_2022_bmvc} & \xmark & \xmark & \tabthird 0.420 & -- & -- & -- & -- \\
  & \xmark & \cmark & -- & 0.483 & 0.509 & 0.533 & 0.552 \\
  & \cmark & \xmark & -- & 0.545 & 0.558 & 0.560 & 0.560 \\
  & \cmark & \cmark & -- & \tabsecond 0.560 & \tabthird 0.598 & \tabsecond 0.620 & \tabthird 0.629 \\
  \midrule
  SignMatch~\cite{signmatch_2026_arxiv} & \xmark & \xmark & \tabfirst 0.556 & -- & -- & -- & -- \\
  & \xmark & \cmark & -- & \tabfirst 0.591 & \tabfirst 0.605 & \tabthird 0.616 & \tabsecond 0.636 \\
  & \cmark & \xmark & -- & 0.537 & 0.577 & 0.575 & 0.575 \\
  & \cmark & \cmark & -- & \tabthird 0.555 & \tabsecond 0.605 & \tabfirst 0.624 & \tabfirst 0.638 \\
  \bottomrule
\end{tabular}
\caption{\textbf{Dataset Scaling for Sign-Spotting.} We train different video backbones on various fractions of the dataset and find that adding more exemplars improves spotting performance. FT refers to finetuning on ISL-5K, whereas CE refers to adding corpus exemplars alongside the dictionary clip during spotting.}
\label{tab:islspot_scaling}
\end{table}

%% file: tables/tab_effect_phase6.tex
\providecommand{\cmark}{\checkmark}
\providecommand{\xmark}{$\times$}
\begin{table}[t]
\centering
\scriptsize
\setlength{\tabcolsep}{3.5pt}
\begin{tabular}{@{}l cc ccccc c@{}}
  \toprule
  & & & \multicolumn{6}{c}{Corpus Exemplars per Sign, Recall@1~$\uparrow$} \\
  \cmidrule(lr){4-9}
  Backbone & FT & R6 & 0 & 1--3 & 4--5 & 6--10 & $>$10 & Avg. \\
  & & & (511) & (1{,}253) & (924) & (2{,}284) & (2{,}822) & (7{,}794) \\
  \midrule
  Video Swin~\cite{transpeller_2022_bmvc} & \xmark & \xmark & 0.153 & 0.329 & 0.469 & 0.626 & 0.691 & 0.552 \\
  & \xmark & \cmark & 0.382 & 0.329 & 0.469 & 0.626 & 0.691 & 0.567 \\
  \cmidrule(l){2-9}
  & \cmark & \xmark & 0.233 & 0.425 & 0.576 & 0.691 & 0.759 & 0.629 \\
  & \cmark & \cmark & 0.566 & 0.423 & 0.600 & 0.683 & 0.771 & 0.656 \\
  \midrule
  SignMatch~\cite{signmatch_2026_arxiv} & \xmark & \xmark & 0.286 & 0.413 & 0.540 & 0.710 & 0.770 & 0.636 \\
  & \xmark & \cmark & 0.589 & 0.413 & 0.541 & 0.710 & 0.770 & 0.656 \\
  \cmidrule(l){2-9}
  & \cmark & \xmark & 0.276 & 0.453 & 0.577 & 0.686 & 0.768 & 0.638 \\
  & \cmark & \cmark & 0.499 & 0.433 & 0.571 & 0.684 & 0.773 & 0.650 \\
  \bottomrule
\end{tabular}
\caption{\textbf{Sign-Spotting by Exemplar Count.} Recall@1 stratified by the number of corpus exemplars the queried sign has after Rounds 1--5, with query counts in brackets. Spotting performance improves as a function of corpus exemplars per sign, remaining low for signs with no exemplars. We mitigate this with a manual round (R6), which improves spotting in every setting. FT refers to finetuning on ISL-5K.}
\label{tab:effect_phase6}
\end{table}

%% file: figures/fig_isl_spot.tex
\begin{figure*}[t]
\centering
\includegraphics[width=\textwidth]{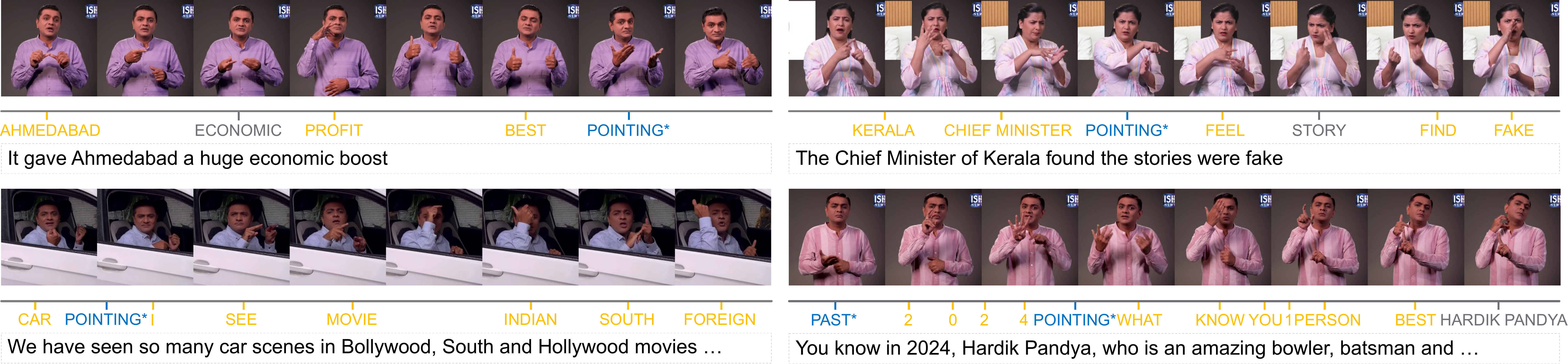}
\caption{\textbf{ISL-Spot annotations.} Frames from a subtitle unit, with the gloss tokens at their marked instants and the corresponding subtitle. Instants in yellow are bound to a sign in our dictionary. Instants in blue are signs that serve a grammatical function, such as pointing or the past indicator. Instants in gray are glosses for which no matching dictionary sign was found.}
\label{fig:islspot}
\end{figure*}

%% file: sec/4_experiments.tex
\section{Experiments}
\label{sec:experiments}

\subsection{Sign-Spotting}

In sign-spotting, we localize a query i.e., a co-articulated sign ($\sim$16 frames), within a continuous signing stream ($\sim$100-900 frames), given reference clips of that sign.

\textbf{Evaluation Protocol} We report on ISL-Spot, where a stream is a subtitle unit and a query is a timestamped sign (see \cref{fig:islspot}). We score every 16-frame window $w_i$ with $f(w_i, q)$ from \cref{sec:data_pipeline} and keep the $k$ lowest-scoring non-overlapping windows. Since the annotator marks an instant rather than a span, we take the sign to occupy the 16 frames centered on it, and count a kept window as a ``hit'' if it overlaps them. Recall@$k$ is the fraction of queries that ``hit'' among the $k$ kept windows.  We de-duplicate repeated queries in a single unit, considering any of its marks as a ``hit''. This gives 7.8K queries over 613 units and 1K signs. For reference, a random scorer that assigns an independent score per window achieves Recall@1 0.108.

\textbf{Baselines} We evaluate three prior video backbones for sign language tasks: SignRep~\cite{signrep_2025_iccv}, a self-supervised method, and Video Swin~\cite{transpeller_2022_bmvc} and SignMatch~\cite{signmatch_2026_arxiv}, which have been used for sign matching and spotting. We consider each backbone with and without finetuning on ISL-5K, following our training recipe in~\cref{subsec:loops}. Finetuned rows are marked FT in~\cref{tab:islspot_scaling} and~\cref{tab:effect_phase6}. We also consider each with and without corpus exemplars in the reference set, i.e., $R_q = \{D_q\} \cup E_q$ against the dictionary clip alone, $R_q = \{D_q\}$. Rows with exemplars are marked CE. 

\textbf{Dataset Scaling} In~\cref{tab:islspot_scaling}, we study the effect of dataset scale by keeping only $x\%$ of the corpus exemplars of each sign, both for finetuning and as references. Recall@1 increases with scale whenever exemplars are used as references. On Video Swin, finetuning and corpus exemplars are complementary: each alone raises Recall@1 from 0.420 to about 0.560 at full scale, and together they reach 0.629. SignRep follows the same trend. On SignMatch, corpus exemplars alone account for nearly all of the gain, with 0.636 for the frozen backbone against 0.638 after finetuning. This suggests a virtuous cycle where corpus exemplars improve proposals more accurate, in turn, yielding more exemplars. 

\textbf{Effect of the additional manual round} After five rounds, spotting accuracy depends strongly on how many corpus exemplars a sign has (\cref{tab:effect_phase6}). Finetuned Video Swin reaches a Recall@1 of 0.759 on signs with more than ten exemplars, but only 0.233 on signs with none. The manual round (\cref{subsec:loops}) targets this cold-start problem. Adding its exemplars (rows marked R6 \cmark) more than doubles Recall@1 on these signs for Video Swin, from 0.233 to 0.566, and roughly doubles it for SignMatch.

\subsection{Sign Recognition}
\label{subsec:sign_recognition}

We evaluate \textit{isolated recognition}, where we classify a clip containing a single sign, and \textit{continuous recognition}, where given a signing sequence, we predict a sequence of glosses.

\input{tables/tab_existing_bench}
\textbf{Evaluation Protocol} For \textit{isolated recognition}, we report top-$k$ accuracy at $k \in \{1, 5\}$. We label synonymous glosses and pool scores within each synonym group before computing these metrics. For \textit{continuous recognition}, we report the word error rate (WER) between the predicted and ground truth gloss sequences, and the mean intersection-over-union (mIoU), treating the two sequences as sets. For both metrics, we follow the protocol of CSLR-Test~\cite{cslr2_2024_arxiv}.

\textbf{Datasets} We evaluate \textit{isolated recognition} on existing ISL datasets, INCLUDE~\cite{include_2020_acmmm} and FDMSE-ISL~\cite{hwgat_2025_paa}, as well as the benchmarks introduced in this paper. Both existing datasets are recorded in a lab: each clip shows one sign, starting from and returning to a rest pose, under fixed cameras and controlled lighting. This leaves two gaps. First, such recordings do not show the variation in hand-shape and mouthing that a sign undergoes in continuous signing. Second, the capture setup does not reflect the conditions in which a recognition system would actually be used. 

In contrast, we evaluate on two benchmarks that address these gaps. In ISL-Spot, each sign in continuous signing is marked, and the 16-frame window centered on the mark is the input. ISL-Live consists of 1{,}330 videos over 311 signs, collected by crowd-sourcing from users of our desktop and mobile app. The videos vary in location, camera quality, viewing angle, lighting and signer identity, and phone users often sign two-handed signs with one hand (see \cref{fig:isl_live} for example). Since a recording is longer than a single sign (e.g., around 5 seconds long), we classify every 16-frame window and rank signs by the summed probabilities of each window's top five predictions. Finally, for \textit{continuous recognition}, we evaluate on the 613 subtitle units of ISL-Spot. These typically last 10-16 seconds and have 22.5 gloss tokens on average.  

\input{tables/tab_sign_recognition}
\textbf{Baselines} We compare two sets of baselines: prior ISL recognition works, which take skeleton poses as input, and video backbones that have been successful on other sign languages such as BSL and ASL. For the former, we consider Sridhar et al.~\cite{include_2020_acmmm} and HW-GAT~\cite{hwgat_2025_paa}, while for the latter, Video Swin~\cite{transpeller_2022_bmvc} and SignMatch~\cite{signmatch_2026_arxiv}.

\input{figures/fig_isl_live}
On the existing datasets, all methods use the released train and test sets. We report the ISL baselines in two ways: (i) as published in their papers, or their released checkpoints if available, and (ii) our reproduction using their released code, trained at 1$\times$ and 8$\times$ the training FLOP budget of the most expensive video backbone (details in the supplementary). Since HW-GAT reports FDMSE-ISL results only for the front view, we obtain its all-view results from the released checkpoint and our reproduction. We evaluate each video backbone under three protocols: $k$-nearest neighbours on frozen features, a linear probe on frozen features, and full finetuning with a classification head.

On our benchmarks, we train every method on ISL-5K (5{,}570 classes). We train the ISL baselines as earlier and the video backbones with KNN and full finetuning. For continuous recognition, we classify 16-frame windows of each subtitle unit in ISL-Spot at a stride of 2 and follow the post-processing of CSLR-Test~\cite{cslr2_2024_arxiv}: consecutive windows with the same prediction (up to synonyms) merge into one gloss, dropped if it spans fewer than $m = 5$ windows.
\input{figures/fig_cslr_qualitative}
\textbf{Analysis} We present our results in~\cref{tab:existing_bench} and~\cref{tab:sign_recognition} where we show that existing ISL benchmarks are saturated: on INCLUDE, the best skeleton and video methods all reach about 97\% Top-1 accuracy with even frozen features from a video backbone being competitive. With full finetuning, the video backbones match HW-GAT on INCLUDE and outperform it on the all-view set of FDMSE-ISL, while HW-GAT needs 8$\times$ the training budget to be competitive.

The gap between the two sets of methods is wider on our benchmarks. On \textit{isolated recognition}, the best video backbone nearly doubles the Top-1 accuracy of the best skeleton baseline on ISL-Spot and nearly triples it on ISL-Live. While for Video Swin, finetuning on ISL-5K improves performance, we find surprisingly that for the recently released SignMatch, frozen features are already competitive, and finetuning does not help across the board. Absolute performance remains low for all methods, with the best Top-1 at 0.211 on ISL-Spot and the best WER at 0.865 and leaves substantial room for future work. We show qualitative results for \textit{continuous recognition} in \cref{fig:cslr_qualitative}.

\subsection{Gloss2Text and Text2Gloss}
\label{subsec:gloss2text_text2gloss}

\input{tables/tab_gloss_to_sentence}

ISL-Spot pairs each subtitle unit's dense glosses with its subtitle. We prompt GPT-5.6 Luna zero-shot to translate glosses into English and back, with and without the previous subtitle as context. Following~\cite{foundincontext_2025_cvpr}, we report BLEU-4, BLEURT, ROUGE-L and CIDEr, and an LLM judge score from 0 to 5 for English (\cref{tab:gloss_to_sentence}).

Gloss2Text translates glosses into spoken language~\cite{phoenix2014t_2018_cvpr}. The LLM partly recovers the subtitle, and adding the previous subtitle as context helps further. This suggests that translating autoregressively, with the previous translation as context~\cite{sincan_2023_iccvw, foundincontext_2025_cvpr}, is a viable path for ISL translation.

Text2Gloss, translates spoken language into signs, often in sign language production~\cite{text2sign_2020_ijcv, progressivetransformers_2020_eccv}, recently with LLMs~\cite{pggslt_2025_neurips}. Naively prompting an LLM fails, using non-lexical signs at the wrong rate: pointing is 6.2\% of signs but 1.7\% of the LLM's, past indicator 0.1\% vs. 7.4\% (see supplementary). ISL-Spot's dense glosses can supply in-context examples and benchmark such approaches.

%% file: tables/tab_existing_bench.tex
\begin{table}[t]
\centering
\scriptsize
\setlength{\tabcolsep}{3pt}
\begin{tabular}{@{}l cc cc cc@{}}
  \toprule
  & \multicolumn{2}{c}{INCLUDE~\cite{include_2020_acmmm}} & \multicolumn{2}{c}{FDMSE-ISL(Front)~\cite{hwgat_2025_paa}} & \multicolumn{2}{c}{FDMSE-ISL(All)} \\
  \cmidrule(lr){2-3} \cmidrule(lr){4-5} \cmidrule(lr){6-7}
  Method & Top-1~$\uparrow$ & Top-5~$\uparrow$ & Top-1~$\uparrow$ & Top-5~$\uparrow$ & Top-1~$\uparrow$ & Top-5~$\uparrow$ \\
  \midrule
  \textcolor{darkgray}{Sridhar et al.~\cite{include_2020_acmmm}} & \textcolor{darkgray}{0.856} & \textcolor{darkgray}{--} & \textcolor{darkgray}{--} & \textcolor{darkgray}{--} & \textcolor{darkgray}{--} & \textcolor{darkgray}{--} \\
  \textcolor{darkgray}{HW-GAT~\cite{hwgat_2025_paa}} & \textcolor{darkgray}{0.978} & \textcolor{darkgray}{0.993} & \textcolor{darkgray}{0.939} & \textcolor{darkgray}{0.992} & \textcolor{darkgray}{0.695} & \textcolor{darkgray}{0.857} \\
  \midrule
  Sridhar et al.$^\ddagger$ & 0.812 & 0.945 & 0.493 & 0.797 & 0.478 & 0.784 \\
  HW-GAT$^\ddagger$ & 0.730 & 0.955 & 0.079 & 0.238 & 0.077 & 0.231 \\
  HW-GAT$^{\ddagger (8\times)}$ & \tabfirst 0.977 & \tabsecond 0.994 & \tabthird 0.807 & \tabthird 0.961 & \tabthird 0.798 & \tabthird 0.959 \\
  \multicolumn{7}{@{}l}{Video Swin~\cite{transpeller_2022_bmvc}} \\
  \quad KNN & 0.811 & 0.953 & 0.562 & 0.771 & 0.453 & 0.667 \\
  \quad Linear probe & 0.918 & \tabthird 0.985 & 0.663 & 0.900 & 0.562 & 0.818 \\
  \quad Full finetune & \tabsecond 0.969 & \tabfirst 0.995 & \tabsecond 0.821 & \tabsecond 0.975 & \tabsecond 0.802 & \tabsecond 0.966 \\
  \multicolumn{7}{@{}l}{SignMatch~\cite{signmatch_2026_arxiv}} \\
  \quad KNN & 0.880 & 0.977 & 0.695 & 0.868 & 0.656 & 0.840 \\
  \quad Linear probe & 0.915 & \tabsecond 0.994 & 0.679 & 0.909 & 0.622 & 0.870 \\
  \quad Full finetune & \tabthird 0.968 & \tabfirst 0.995 & \tabfirst 0.881 & \tabfirst 0.989 & \tabfirst 0.874 & \tabfirst 0.987 \\
  \bottomrule
\end{tabular}
\caption{\textbf{Existing ISL benchmarks.} Isolated recognition on INCLUDE and FDMSE-ISL. Gray rows are scores \textit{as reported}, or from running released checkpoints. Rows marked $^\ddagger$ are our reproductions at matching compute, and $^{\ddagger(8\times)}$ at 8$\times$ the compute. These benchmarks are saturated, and video backbones pretrained on other sign languages match or outperform existing baselines.}
\label{tab:existing_bench}
\end{table}

%% file: tables/tab_sign_recognition.tex
\begin{table}[t]
\centering
\scriptsize
\setlength{\tabcolsep}{3pt}
\begin{tabular}{@{}l cc cc cc@{}}
  \toprule
  & \multicolumn{4}{c}{ISL-Spot} & \multicolumn{2}{c}{ISL-Live} \\
  \cmidrule(lr){2-5} \cmidrule(lr){6-7}
  & \multicolumn{2}{c}{Isolated} & \multicolumn{2}{c}{Continuous} & \multicolumn{2}{c}{Isolated} \\
  \cmidrule(lr){2-3} \cmidrule(lr){4-5} \cmidrule(lr){6-7}
  Method & Top-1~$\uparrow$ & Top-5~$\uparrow$ & WER~$\downarrow$ & mIoU~$\uparrow$ & Top-1~$\uparrow$ & Top-5~$\uparrow$ \\
  \midrule
  Sridhar et al.~\cite{include_2020_acmmm}$^\ddagger$ & 0.050 & 0.129 & 0.972 & 0.030 & 0.027 & 0.099 \\
  HW-GAT~\cite{hwgat_2025_paa}$^{\ddagger (8\times)}$ & 0.111 & 0.237 & 0.946 & 0.059 & 0.062 & 0.162 \\
  \multicolumn{7}{@{}l}{Video Swin~\cite{transpeller_2022_bmvc}} \\
  \quad KNN & 0.142 & 0.241 & 0.909 & 0.091 & 0.043 & 0.111 \\
  \quad Full finetune & \tabfirst 0.211 & \tabsecond 0.395 & \tabfirst 0.865 & \tabfirst 0.137 & \tabthird 0.127 & \tabthird 0.272 \\
  \multicolumn{7}{@{}l}{SignMatch~\cite{signmatch_2026_arxiv}} \\
  \quad KNN & \tabsecond 0.210 & \tabthird 0.348 & \tabthird 0.893 & \tabthird 0.112 & \tabfirst 0.170 & \tabfirst 0.354 \\
  \quad Full finetune & \tabthird 0.209 & \tabfirst 0.399 & \tabsecond 0.869 & \tabsecond 0.130 & \tabsecond 0.153 & \tabsecond 0.342 \\
  \bottomrule
\end{tabular}
\caption{\textbf{New ISL benchmarks.} Isolated and continuous recognition on ISL-Spot and isolated on ISL-Live. All methods are trained on ISL-5K, those marked $^\ddagger$ are trained with the baselines' released code. Video backbones outperform skeleton baselines, yet performance remains low. These benchmarks are far from saturated.}
\label{tab:sign_recognition}
\end{table}

%% file: figures/fig_isl_live.tex
\begin{figure}[t]
\centering
\includegraphics[width=\columnwidth]{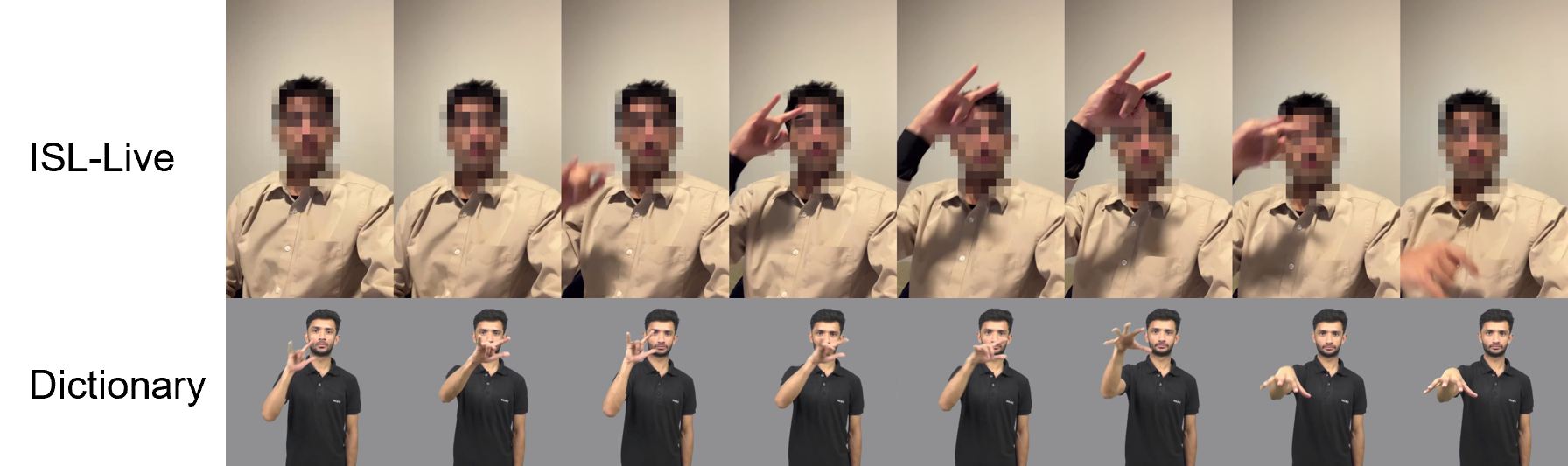}
\caption{\textbf{Example from ISL-Live}: Frames of the sign for ``airport'', collected through our mobile and desktop apps. Such recordings are challenging as (i) large parts of the body fall outside the frame, and (ii) environment and clothing is unconstrained. For example, the hands have little contrast against the shirt.}
\label{fig:isl_live}
\end{figure}

%% file: figures/fig_cslr_qualitative.tex
\begin{figure*}[t]
\centering
\includegraphics[width=\textwidth]{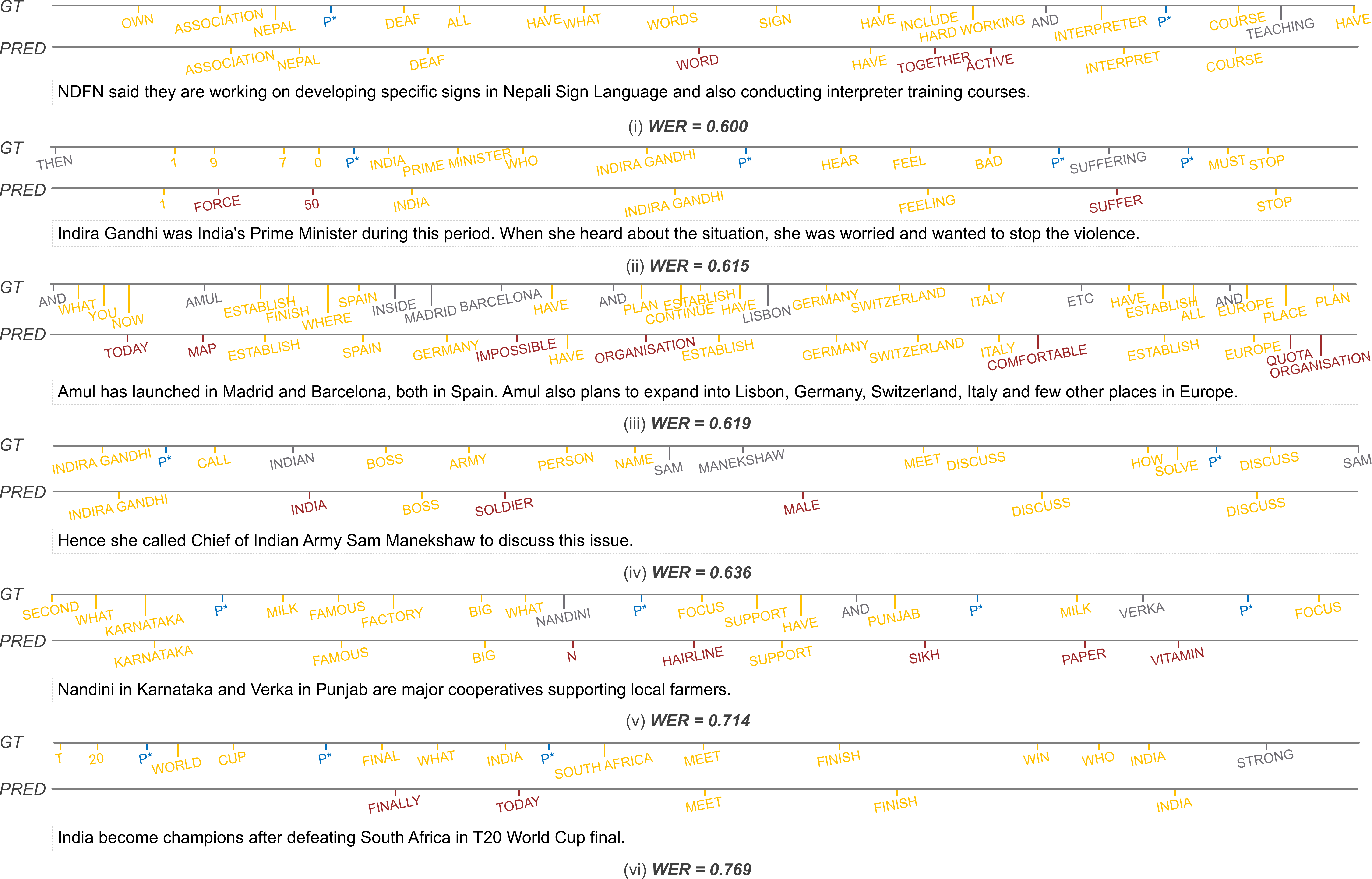}
\caption{\textbf{Qualitative CSLR results.} We show \textit{continuous recognition} with SignMatch on ISL-Spot, with annotated (GT) and predicted (PRED) glosses. In GT, yellow glosses are bound to a dictionary sign, blue ones serve a grammatical function, such as pointing, and gray ones have no matching dictionary sign. In PRED, a gloss is yellow if it or a synonym is among the bound glosses, and red otherwise. In (i), 6 of 15 bound glosses are recognized, 3 are wrong and 6 missed (WER = 9/15). In (vi), only 3 of 13 are recognized, 2 wrong and 8 missed (WER = 10/13). Some red glosses are near misses, e.g., (iv) ``soldier'' for ``army'' and (v) ``Nandini'' fingerspelled as ``N''.}
\label{fig:cslr_qualitative}
\end{figure*}

%% file: tables/tab_gloss_to_sentence.tex
\begin{table}[t]
\centering
\scriptsize
\setlength{\tabcolsep}{3pt}
\begin{tabular}{@{}l ccccc@{}}
  \toprule
  LLM input & BLEU-4~$\uparrow$ & BLEURT~$\uparrow$ & ROUGE-L~$\uparrow$ & CIDEr~$\uparrow$ & LLM~$\uparrow$ \\
  \midrule
  Gloss & 6.5 & 55.6 & 26.4 & 65.5 & 3.92 \\
  \quad + previous subtitle & 8.0 & 58.3 & 29.2 & 76.6 & 4.24 \\
  \midrule
  Subtitle & 1.1 & 26.1 & 20.3 & 41.9 & -- \\
  \quad + previous subtitle & 1.0 & 25.9 & 20.5 & 40.9 & -- \\
  \bottomrule
\end{tabular}
\caption{\textbf{Text2Gloss and Gloss2Text.} Zero-shot LLM translation on ISL-Spot, with and without the previous subtitle as context, both for translating from gloss to subtitle and subtitle to gloss.}
\label{tab:gloss_to_sentence}
\end{table}

%% file: sec/5_limitations.tex

%% file: sec/6_conclusion.tex
\section{Conclusion}
\label{sec:conclusion}

We present datasets for training and evaluating sign language tasks in ISL, enabled by two insights. First, a video backbone pretrained on a different sign language can spot signs in a news corpus when guided by subtitle cues. Second, collecting corpus exemplars sets off a virtuous cycle, in which exemplars improve spotting and better spotting yields more exemplars. We introduce two benchmarks, ISL-Spot and ISL-Live, which widen the scope of ISL research from lab-captured isolated signs to continuous signing and recordings outside the lab. On these two, we extensively evaluate prior ISL methods and establish strong baselines.

However, our annotations omit non-manual features such as mouth morphemes carrying meaning, e.g., signing ``cup'' with pursed lips to indicate a small cup. We also do not label sign modulations, such as the intensity that distinguishes ``hot'' from ``very hot''. We do not cover conversational signing, which differs in register from news broadcasts. We discuss future work in the supplementary.

%% file: sec/7_llm_usage.tex
\section{LLM Usage Statement} Claude Code was used for writing, making figures and code implementation. For writing, every section was researched and written by the authors, including decisions on what to write. Claude Code was used in a multi-turn manner to help rewrite in an academic register and to trim words. For making figures, all figures were assembled in PowerPoint. Claude Code was used to make some graphics via code generation, e.g., the heatmap in \cref{fig:mining_loop}. For writing code, due to the nature in which capabilities have evolved since the project's inception, there was no single way in which Claude Code was used. There was a mix of pre-LLM style hand-typing with print statements, debug traces and building scaffolds, as well as Claude Code assisted multi-turn code editing. As an example, the scope of each Claude Code edit was limited to 10-15 lines of Python code followed by a review, with extensive testing (with the help of Claude Code) and manual reading after each turn. Completely autonomous workflows were not used.  

\section{Acknowledgment}

This work would not have been possible without the help and support of many people. We thank Ruma Roka and the Noida Deaf Society, especially Alok Kumar, Rahul Olla, and Nishant Soni, for helping get this project off the ground. We thank Bellamie Bachleda and Andesha Mangla for their endless patience in explaining the subtleties of sign languages. Finally, we thank Holly Rushmeier for insightful discussions, encouragement, and feedback on the draft.

%% file: sec/X_suppl.tex
\clearpage
\setcounter{page}{1}
\maketitlesupplementary
\appendix

\section{Positionality Statement}
\label{sec:positionality}

Following the practice recommended by Desai et al.~\cite{desai_2024_signlang}, we state the backgrounds of the authors, of the annotators, and of the signers in the data.

All authors are hearing and do not sign. None had a prior relationship with the Deaf community. The collaboration began through one of the authors' informal correspondence with an NGO (Noida Deaf Society) that runs a school for Deaf children. The research agenda, the choice of the ISLRTC dictionary, the gloss binding rule and the word list were decided by the first author.

ISL-Spot was annotated by Nishant Soni, who has a Deaf or Hard of Hearing (DHH) family member and works at the NGO. In-domain exemplars were verified by a team of annotators: Gunjan Saini, a hearing signer proficient in ISL, who works with DHH children at a charitable school for children with disabilities in Noida, Arpan Sharma, who is DHH, and Rohit Pandey, who holds a diploma in Indian Sign Language from ISLRTC. Rahul Olla, who has a DHH family member and works at the NGO, consulted on annotation interfaces and task design. Annotators were recruited by word of mouth, through Rahul Olla and through contacts at ISLRTC.

The signers in the data are from ISH News, which is run by India Signing Hands, a Deaf-founded company whose news team, by its own description, consists of 7 Deaf professionals, 2 CODAs (Children of Deaf Adults) and 2 hearing members \cite{ishnews_2026_web}. Its staff includes both Deaf signers and ISL interpreters. 
    
The backbone is pretrained on BOBSL, an interpreter corpus of British Sign Language. The signer cropping algorithm uses DWPose pose estimates. The dictionary is the Indian government ISLRTC dictionary.

\section{Additional Implementation Details}

\subsection{Training recipe}

Here we describe the data augmentations for the video backbones and how we sample the positive and negative pairs used to learn the dissimilarity $d(\cdot, \cdot)$.

\paragraph{Data Augmentation}

We apply standard spatial, temporal and photometric augmentations, including zoom, rotation, perspective warp, frame dropping, color jitter, Gaussian blur, JPEG compression and a horizontal flip, which makes the model invariant to signer handedness. We also simulate overexposure and film grain, among others. 

\paragraph{Positive and negative sampling}

To learn $d(\cdot, \cdot)$ (\cref{subsec:loops}), we collect for each dictionary entry $q$ its reference set $R_q = \{D_q\} \cup E_q$, and draw positive and negative pairs with equal probability. A positive pair is two clips from the same $R_q$, either the dictionary clip and an exemplar or two exemplars, augmented independently and labeled 1. Negatives, labeled 0, are of two kinds. A labeled negative selects a candidate the annotator rejected for $q$. A synthetic negative selects a clip from $R_p$, $p \neq q$, or pairs an
exemplar with a random segment of the same video.

\subsection{Details of annotation rounds}

In \cref{tab:rounds}, we show the settings that change across annotation rounds. In the first round, we use the pretrained Video Swin with cosine distance, and in later rounds we finetune it on the data collected so far. The average reference set size grows until round 4 and then drops, as round 4 more than triples the number of dictionary entries and the new entries have smaller reference sets. In rounds 1 and 2, we use any subtitle cue that contains the entry's word. From round 3, we keep a cue only if an LLM judges the word to be used in the entry's sense. We use Claude Haiku 4.5 in rounds 3 and 4, and switch to GPT-5.6 Luna from round 5 as it was more cost-effective.

We add this filter because subtitles often use the word in a different sense, e.g., ``fire'' (flame) vs. ``fire'' (relieve of duty), and such subtitle cues are unlikely to contain the sign. We give the LLM the word, the entry's meaning and the subtitle, and ask whether the entry's sign would be used for the word in this context. We instruct it to answer yes if the core concept is the same.

\input{tables/tab_rounds}

\section{Dataset Details}

\paragraph{Dataset statistics}

In \cref{fig:isl_5k_hist}, we plot the verified exemplar count for each dictionary entry for ISL-5K. The median dictionary entry has 4 verified exemplars with 47 as the maximum. In \cref{fig:isl_spot_gap_marks}, we plot the gap (in seconds) between consecutive marked signs. We find that consecutive signs are roughly 0.6 seconds apart, which comes to $\sim$16 frames at 25 fps and motivates our use of a 16-frame window.

\input{figures/fig_isl_5k_hist}
\input{figures/fig_isl_spot_gap_marks}

\paragraph{Annotation interface}

We use two interfaces to annotate ISL-5K (\cref{fig:isl_5k_app}). In rounds 1 to 5, the annotator is shown the candidates for a dictionary sign and clicks on the ones to accept. In round 6, the annotator pauses the video on the sign and clicks ``Mark sign''. The interface for ISL-Spot (\cref{fig:isl_spot_app}) is inspired by VIA~\cite{via_2019_acmmm}. In rounds 1 to 5, a candidate takes 8 to 9 seconds. In round 6, each subtitle cue takes 29 seconds and yields at most one exemplar. Hence, round 6 is more time-consuming per exemplar than rounds 1 to 5, but it helps ensure dictionary coverage. Finally, in ISL-Spot, where every sign is marked, one hour of dense annotations takes roughly 35 hours of annotator effort.

\paragraph{Annotator Compensation}

For ISL-5K, we paid roughly 4 rupees (INR) per dictionary entry in each of rounds 1 to 5, for a total of roughly 60,000 rupees over the five rounds. For the sixth round, in which the annotator marks signs directly without proposals, we set a total pay of 12,000 rupees. For ISL-Spot, we paid 15,000 rupees per hour of annotated video. 

\paragraph{Additional Examples from ISL-5K}

In \cref{fig:isl_5k_examples} and \cref{fig:isl_5k_examples_2}, we show additional examples from ISL-5K, including a dictionary clip and the mined exemplars. 

\section{Additional Experimental Details}

\subsection{FLOP budget for Baselines}

We match the training compute of the skeleton baselines to that of the video backbones. With \texttt{torch.utils.flop\_counter}, we measure $C$, the FLOPs of one forward pass of SignMatch, the most expensive video backbone, on a single example. With our batch size $B = 32$ and 4{,}000 training steps, the budget is:

\begin{equation}
  F = 4{,}000 \cdot B \cdot C.
\end{equation}

A skeleton baseline $i$ with per-example forward cost $C_i$ and batch size $B_i$ is trained for:
  
\begin{equation}
  S_i = \frac{F}{B_i \cdot C_i}
\end{equation}
  
steps at the matching budget ($1\times$), and for $8 S_i$ steps at $8\times$. We count forward passes only. The backward pass costs roughly a fixed multiple of the forward pass for every model, so it cancels in $S_i$.

\subsection{ISL-Live Evaluation by Signer}
\label{sec:isllive_author_split}

\input{figures/fig_isllive_author_split}

ISL-Live was collected between February and September 2026 through our desktop and mobile apps, which prompted a user with a dictionary sign and recorded their attempt. Every recording was checked manually. Recordings that did not show the prompted sign were removed. We evaluated with the protocol of \cref{subsec:sign_recognition} and characterized accuracy by signer split. \cref{tab:isllive_author_split} reports Top-1 and Top-5 accuracy separately for each signer group, and \cref{fig:isllive_author_hist} shows each group's share of the videos. Although the two authors signed most of the videos, their recordings do not make the benchmark easier. For every method, accuracy on other signers' videos lies between that on Author 1's and Author 2's.

\subsection{Qualitative results: Text2Gloss \& Gloss2Text}

To supplement our quantitative results in \cref{subsec:gloss2text_text2gloss}, we show qualitative examples for Text2Gloss and Gloss2Text, using an LLM, on ISL-Spot in \cref{fig:tg_qual_all}. 

\input{figures/fig_telescope}

\section{Future Work}

We find that performance on ISL-Spot remains low for all methods (\cref{subsec:sign_recognition}), and we hope this excites the community as a new challenge for developing better sign language models.

Although our annotations, especially our approach of binding them to a dictionary, are an important first step, we hope to enrich them further with more advanced facets of sign language, such as the non-manual features and sign modulations that they omit, while keeping the annotation burden low.

Further examples of such facets are (i) the form of each sign, i.e., its handshape, location, orientation and movement. Beyond aiding language understanding, annotating and predicting these features can help build language learning tools that give feedback on the correct form, especially for hearing people, e.g., parents of Deaf children, who are learning ISL. (ii) classifier handshapes, which stand for a class of referents, e.g., round objects such as the sun, the moon and a bowl~\cite{sinha_2018_gallaudet} (here, the sun would be the referent and the round handshape would be the classifier). Annotating them could enable hierarchical models that first predict the class and then the gloss given the class, which may be more robust. (iii) the roles of pointing, which we currently annotate with a single token. Pointing is one form of indexing, which directs attention to a referent and can also be done with eye gaze~\cite{sinha_2018_gallaudet}. There is no single pointing sign, as its form depends on its role, e.g., pointing at a referent that is present or at a location in space assigned to an absent one. (iv) the role of the non-dominant hand, which can hold a reference object or a list of items while the dominant hand signs or points to it. 

Furthermore, we plan to densify the annotations of ISL-5K using linguistic priors and rules. For example, a phrase such as ``white house'' is signed as ``white'' followed by ``house''. Spotting ``house'' thus limits the window in which ``white'' can occur. Incorporating these cues may help us further scale our annotations without relying excessively on manual effort.  

Finally, we hope to label each sign in the dictionary with the geographical region where it is used to help a Deaf user better understand regional contexts.

\input{figures/fig_tg_qual_all}

\input{figures/fig_isl_5k_app}

\input{figures/fig_isl_spot_app}

\input{figures/fig_isl_5k_examples}

\input{figures/fig_isl_5k_examples_2}

%% file: tables/tab_rounds.tex
\providecommand{\cmark}{\checkmark}
\providecommand{\xmark}{$\times$}
\begin{table}[t]
\centering
\scriptsize
\setlength{\tabcolsep}{5pt}
\begin{tabular}{@{}l ccccc@{}}
  \toprule
  Round & 1 & 2 & 3 & 4 & 5 \\
  \midrule
  Learned Scorer & \xmark & \cmark & \cmark & \cmark & \cmark \\
  Avg. $|R_q|$ & 1.00 & 2.29 & 4.33 & 6.74 & 4.50 \\
  Word-sense Filter & -- & -- & Haiku 4.5 & Haiku 4.5 & GPT-5.6-Luna \\
  \bottomrule
\end{tabular}
\caption{\textbf{Annotation Round Settings.} We show per-round settings, including whether the dissimilarity model is trained on ISL, the average size of the reference set $|R_q|$ at the start of the round, and the LLM used as the word-sense filter.}
\label{tab:rounds}
\end{table}

%% file: figures/fig_isl_5k_hist.tex
\begin{figure}[t]
\centering
\includegraphics[width=\columnwidth]{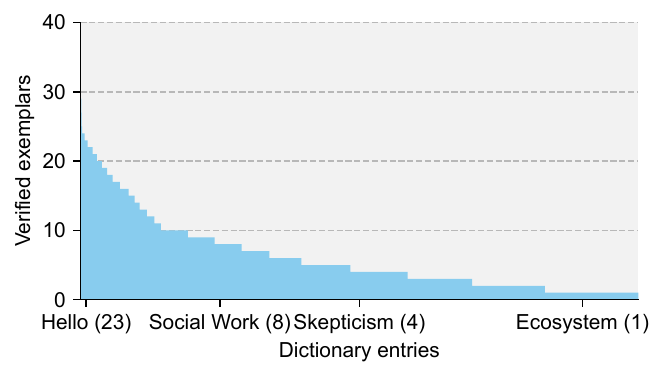}
\caption{\textbf{ISL-5K Verified Exemplars by Sign.} The number of verified exemplars for each of our roughly 5.5K dictionary entries, sorted by count. Ticks mark four entries, with their number of exemplars in parentheses. As noted for BSL-1K~\cite{bsl1k_2020_eccv}, the long tail reflects commonly observed patterns in natural language.}
\label{fig:isl_5k_hist}
\end{figure}

%% file: figures/fig_isl_spot_gap_marks.tex
\begin{figure}[t]
\centering
\includegraphics[width=\columnwidth]{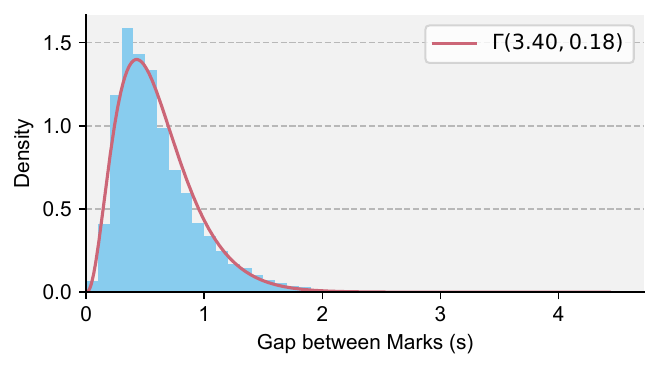}
\caption{\textbf{ISL-Spot Gap Between Marks.} We plot the histogram of gaps between consecutive marked signs and fit a simple parametric model: Gamma distribution $\Gamma(k, \theta)$ with shape $k = 3.40$ and scale $\theta = 0.18$\,s. Signs occur with some regularity, with mean gap $k\theta = 0.61$\,s roughly corresponding to 16 frames, our chosen window size.}
\label{fig:isl_spot_gap_marks}
\end{figure}

%% file: figures/fig_isllive_author_split.tex
\begin{figure}[t]
\centering
\begin{minipage}{\columnwidth}
  \centering
  \input{tables/tab_isllive_author_split}
  \captionof{table}{\textbf{ISL-Live sign recognition by signer split.} We present results separately for videos signed by \textit{Author 1}, \textit{Author 2}, and all other signers. For every method and metric, the score on \textit{Other} falls between the scores on the two authors, which suggests that the author-signed subset we release is not skewed towards easier or harder videos.}
  \label{tab:isllive_author_split}
\end{minipage}
\\[1em]
\begin{minipage}{\columnwidth}
  \centering
  \includegraphics[width=0.85\columnwidth]{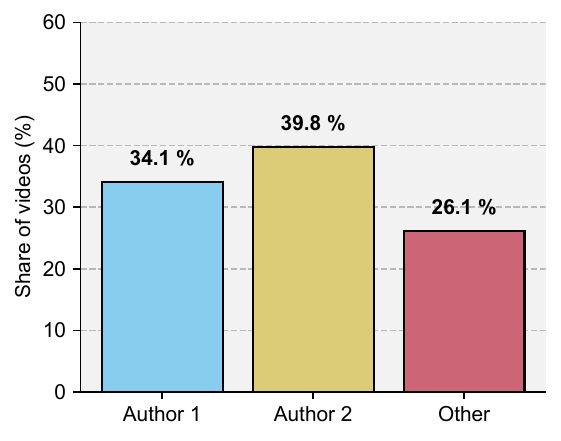}
  \caption{\textbf{ISL-Live by signer split.} We present the share of ISL-Live videos by signer. We will release the subset of this dataset that is signed by \textit{Author 1} and \textit{Author 2}.}
  \label{fig:isllive_author_hist}
\end{minipage}
\end{figure}

%% file: tables/tab_isllive_author_split.tex
\scriptsize
\setlength{\tabcolsep}{3pt}
\begin{tabular}{@{}l cc cc cc@{}}
  \toprule
  & \multicolumn{2}{c}{Author 1 } & \multicolumn{2}{c}{Author 2 } & \multicolumn{2}{c}{Other} \\
  \cmidrule(lr){2-3} \cmidrule(lr){4-5} \cmidrule(lr){6-7}
  Method & Top-1~$\uparrow$ & Top-5~$\uparrow$ & Top-1~$\uparrow$ & Top-5~$\uparrow$ & Top-1~$\uparrow$ & Top-5~$\uparrow$ \\
  \midrule
  Sridhar et al.$^\ddagger$ & 0.042 & 0.156 & 0.009 & 0.068 & 0.035 & 0.072 \\
  HW-GAT$^{\ddagger (8\times)}$ & 0.088 & 0.214 & 0.025 & 0.093 & 0.086 & 0.199 \\
  \multicolumn{7}{@{}l}{Video Swin} \\
  \quad KNN & 0.073 & 0.172 & 0.017 & 0.064 & 0.043 & 0.104 \\
  \quad Full finetune & \tabthird 0.183 & \tabthird 0.359 & \tabsecond 0.091 & \tabfirst 0.227 & \tabthird 0.110 & \tabthird 0.228 \\
  \multicolumn{7}{@{}l}{SignMatch} \\
  \quad KNN & \tabfirst 0.240 & \tabfirst 0.471 & \tabfirst 0.095 & \tabthird 0.195 & \tabfirst 0.193 & \tabfirst 0.444 \\
  \quad Full finetune & \tabsecond 0.220 & \tabsecond 0.460 & \tabthird 0.089 & \tabsecond 0.216 & \tabsecond 0.161 & \tabsecond 0.380 \\
  \bottomrule
\end{tabular}

%% file: figures/fig_telescope.tex
\begin{figure}[t]
\centering
\includegraphics[width=\columnwidth]{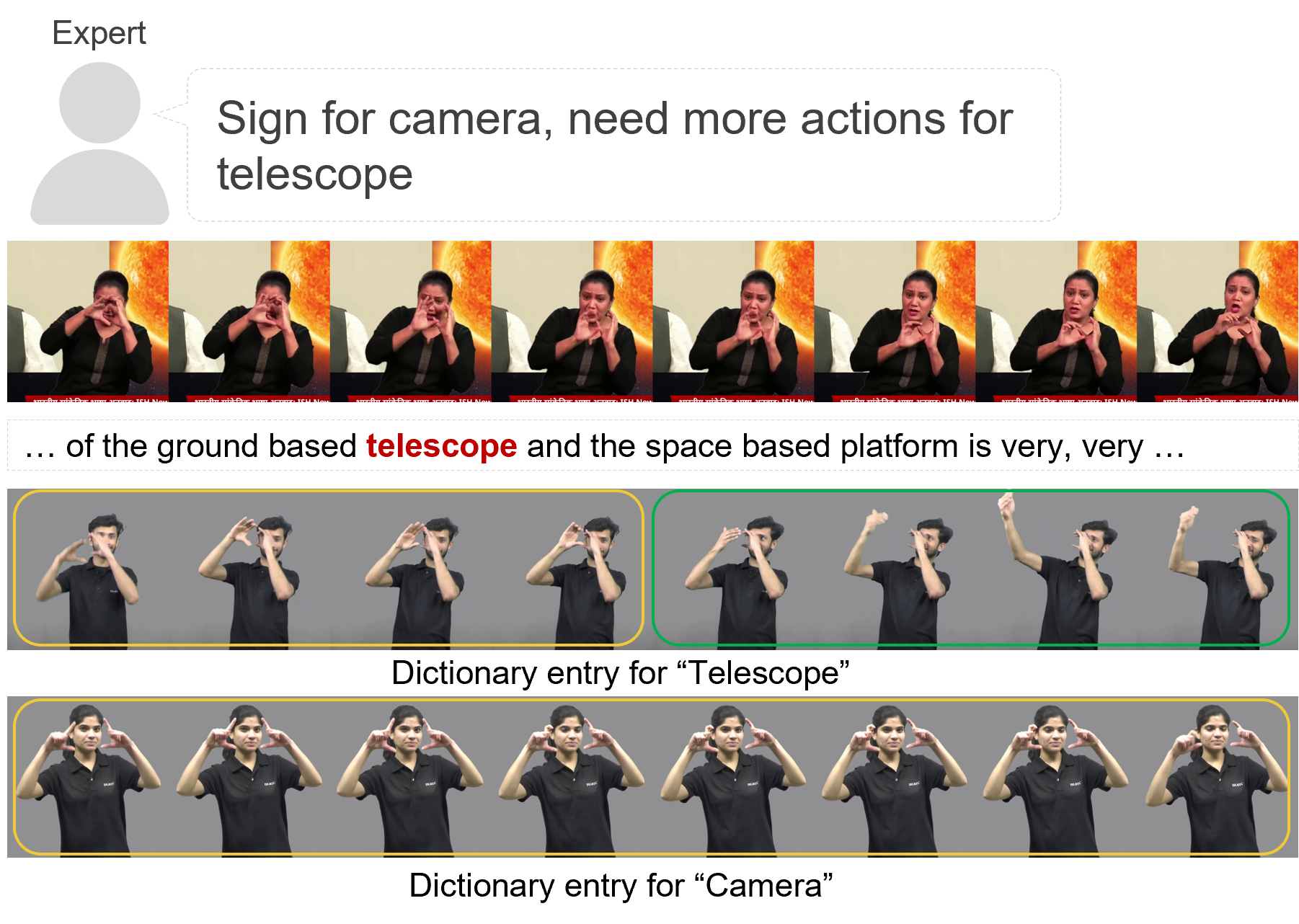}
\caption{\textbf{Binding example for an ambiguous case.} We illustrate one of the cases described in the main text. The dictionary sign for ``telescope'' has two parts: one that depicts a lens (yellow) and an arm extension that depicts the length of the telescope (green). The presenter in the candidate signs only the first part, which on its own matches the dictionary sign for ``camera''. The context in the subtitle helps us disambiguate and we bind the candidate to the entry for ``telescope''.}
\label{fig:telescope}
\end{figure}

%% file: figures/fig_tg_qual_all.tex
\begin{figure*}[t]
\centering
\includegraphics[width=\textwidth]{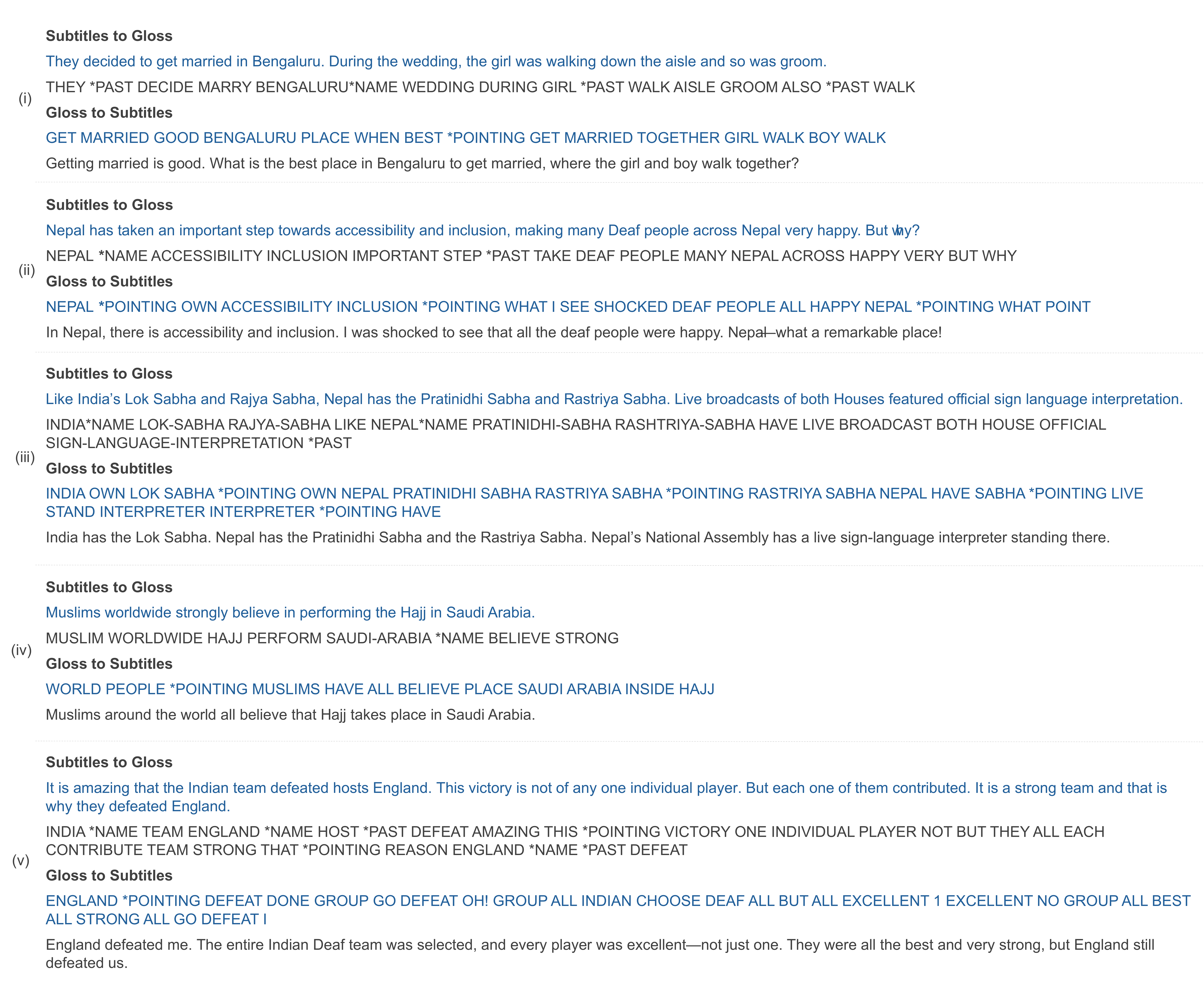}
\caption{\textbf{Text2Gloss and Gloss2Text examples.} We show the ground truth in blue and the LLM output for the task underneath. For subtitles to gloss, the LLM tends to keep the spoken language order: in (v) it signs INDIA before ENGLAND, where the actual gloss opens with ENGLAND. It adds gloss tokens for words that are not signed, e.g., in (ii) it produces ACROSS. It also uses *NAME and *PAST far more often than the annotator does, e.g., (iii) and (v). For gloss to subtitles, the LLM subtly changes the meaning, e.g., (i) and (iv).}
\label{fig:tg_qual_all}
\end{figure*}

%% file: figures/fig_isl_5k_app.tex
\begin{figure*}[t]
\centering
\includegraphics[width=\textwidth]{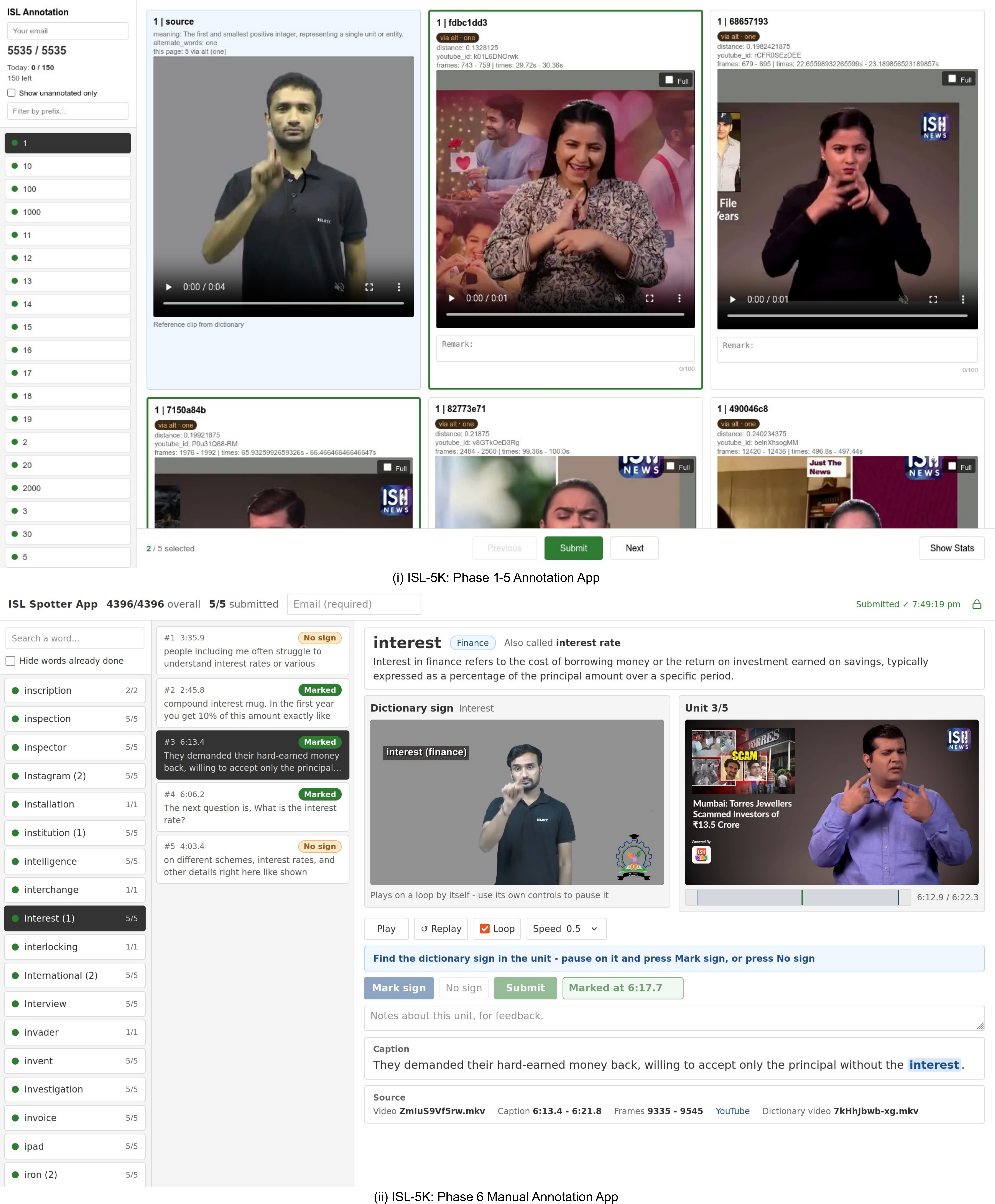}  \caption{\textbf{Annotation interfaces for ISL-5K.} (i) In rounds 1 to 5, the annotator is shown the candidates for a dictionary sign and clicks on the ones to accept. (ii) In round 6, the annotator pauses the video on the sign and clicks ``Mark sign'' to record that instant.}
\label{fig:isl_5k_app}
\end{figure*}

%% file: figures/fig_isl_spot_app.tex
\begin{figure*}[t]
\centering
\includegraphics[width=\textwidth]{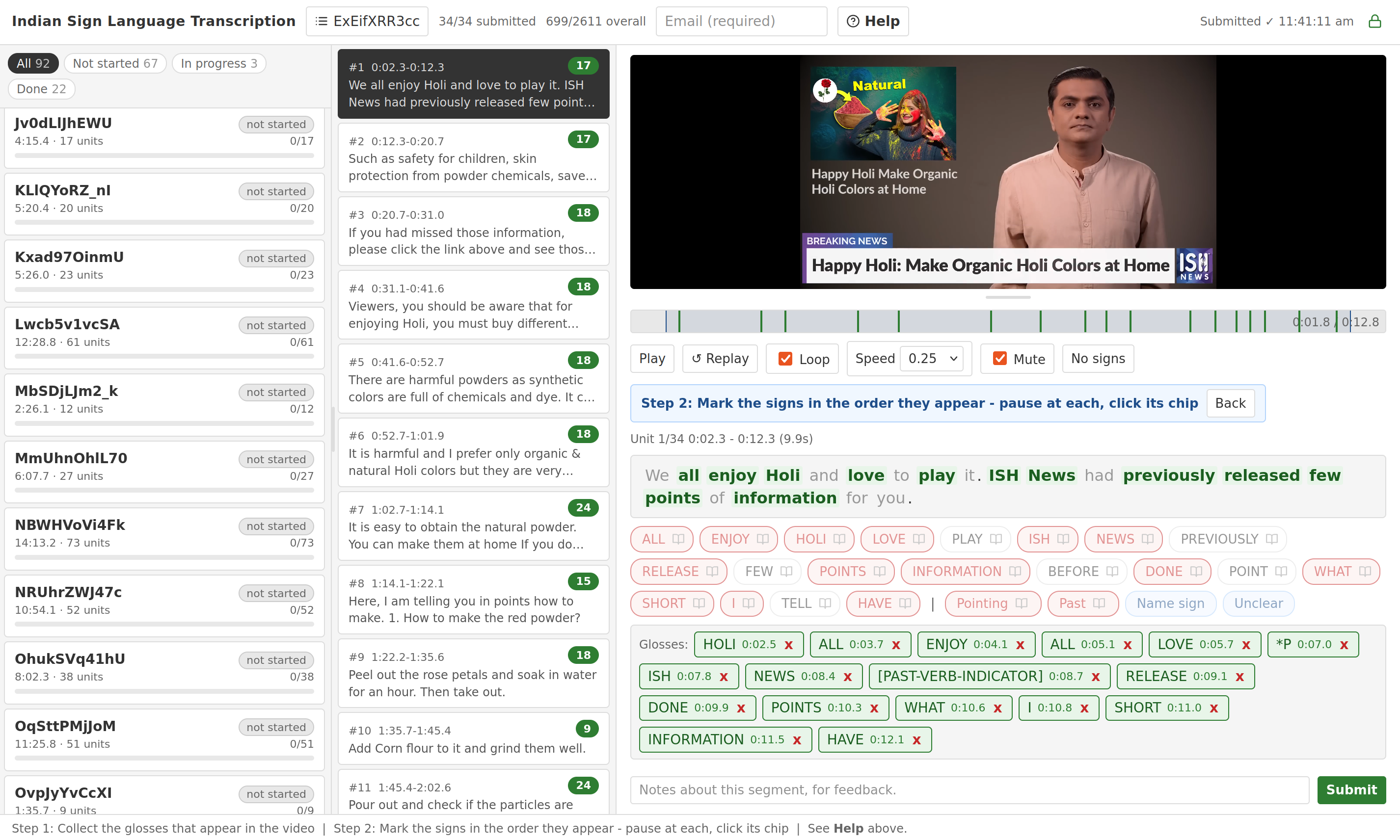}
\caption{\textbf{Annotation interface for ISL-Spot.} To keep task complexity manageable, annotation is done in two passes. In the first pass, the annotator watches the video, collects the glosses that appear, and binds each to a dictionary entry. In the second pass, the annotator pauses the video at each sign and clicks its gloss to record the timestamp. One hour of video takes $\sim$35 hours of annotator effort.}

\label{fig:isl_spot_app}
\end{figure*}

%% file: figures/fig_isl_5k_examples.tex
\begin{figure*}[t]
\centering
\includegraphics[width=\textwidth]{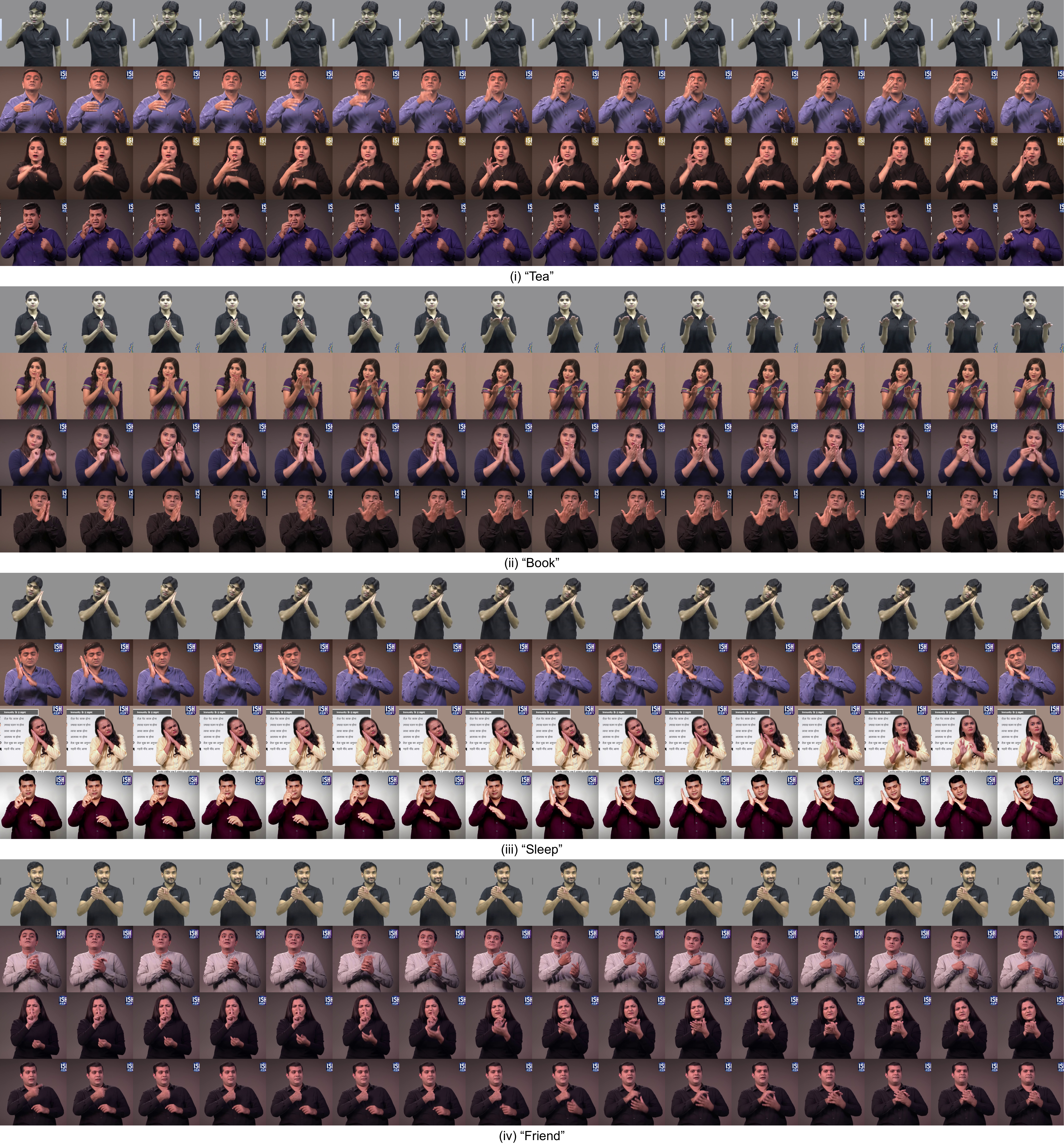}
\caption{\textbf{Examples from ISL-5K.} For commonly used words, such as ``tea'', ``book'', ``sleep'' and ``friend'', we illustrate the dictionary clip and three mined exemplars.}
\label{fig:isl_5k_examples}
\end{figure*}

%% file: figures/fig_isl_5k_examples_2.tex
\begin{figure*}[t]
\centering
\includegraphics[width=\textwidth]{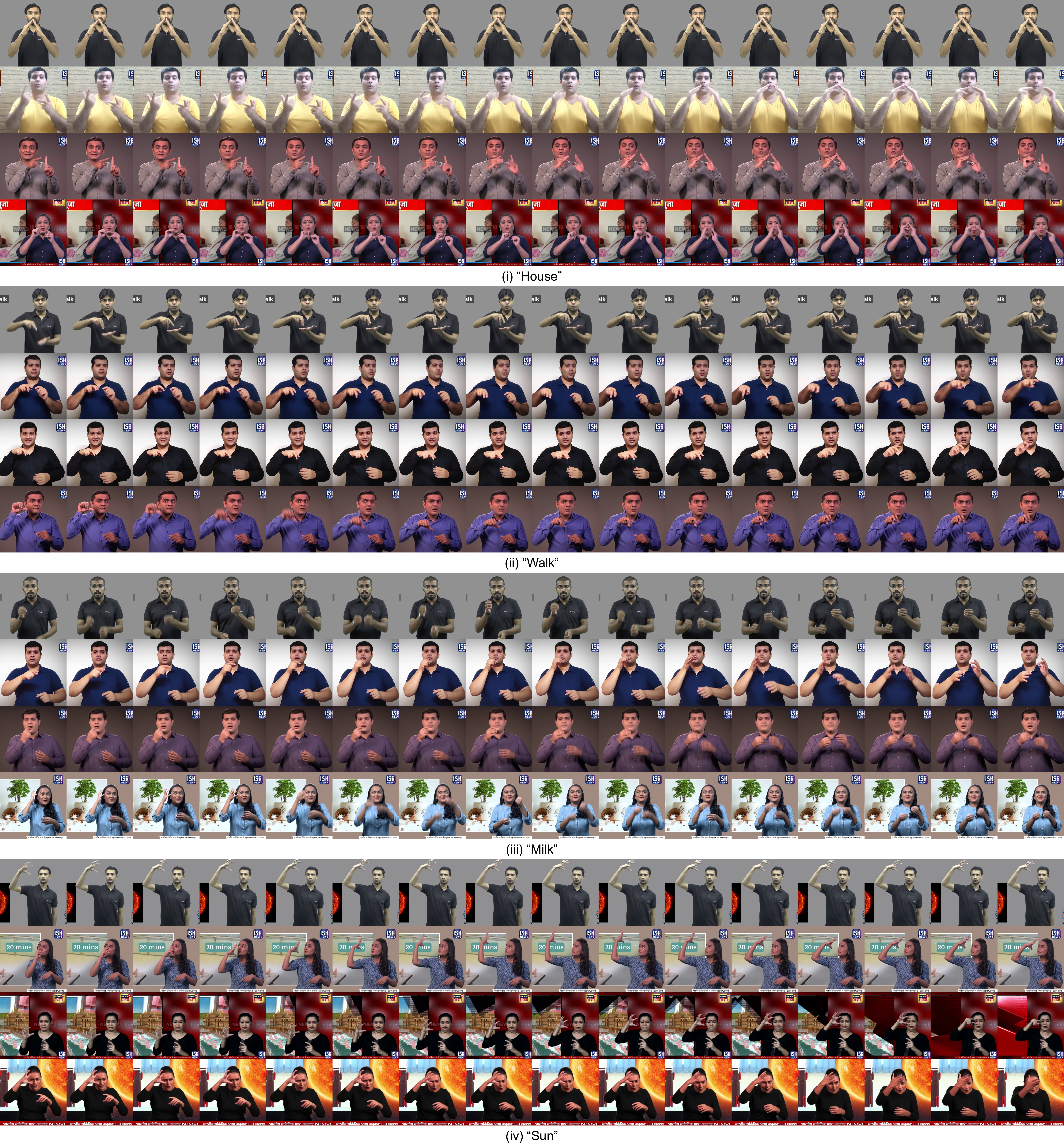}
\caption{\textbf{Examples from ISL-5K.} For commonly used words, such as ``house'', ``walk'', ``milk'' and ``sun'', we illustrate the dictionary clip and three mined exemplars.}
\label{fig:isl_5k_examples_2}
\end{figure*}

%% file: main.bib
@String(CVPR= {IEEE Conf. Comput. Vis. Pattern Recog.})

@String(ICCV= {Int. Conf. Comput. Vis.})

@String(ECCV= {Eur. Conf. Comput. Vis.})

@String(BMVC= {Brit. Mach. Vis. Conf.})

@String(ACMMM= {ACM Int. Conf. Multimedia})

@String(ACCV  = {ACCV})

@String(ICLR = {Int. Conf. Learn. Represent.})

@String(CVPR  = {CVPR})

@String(ICCV  = {ICCV})

@String(ECCV  = {ECCV})

@String(BMVC  =	{BMVC})

@String(ACMMM = {ACM MM})

@String(ICLR  = {ICLR})

@inproceedings{include_2020_acmmm,
  author    = {Sridhar, Advaith and Ganesan, Rohith Gandhi and Kumar, Pratyush and Khapra, Mitesh},
  title     = {{INCLUDE}: A Large Scale Dataset for Indian Sign Language Recognition},
  booktitle = ACMMM,
  pages     = {1366--1375},
  year      = {2020},
  doi       = {10.1145/3394171.3413528}
}

@article{hwgat_2025_paa,
  author  = {Patra, Suvajit and Maitra, Arkadip and Tiwari, Megha and Kumaran, K. and Prabhu, Swathy and Punyeshwarananda, Swami and Samanta, Soumitra},
  title   = {Hierarchical Windowed Graph Attention Transformer Encoder and a Large Scale Dataset for Indian Sign Language Recognition},
  journal = {Pattern Analysis and Applications},
  volume  = {28},
  number  = {3},
  pages   = {148},
  year    = {2025},
  doi     = {10.1007/s10044-025-01529-3}
}

@misc{cslr2_2024_arxiv,
  author        = {Raude, Charles and Prajwal, K R and Momeni, Liliane and Bull, Hannah and Albanie, Samuel and Zisserman, Andrew and Varol, G{\"u}l},
  title         = {A Tale of Two Languages: Large-Vocabulary Continuous Sign Language Recognition from Spoken Language Supervision},
  year          = {2024},
  eprint        = {2405.10266},
  archivePrefix = {arXiv},
  primaryClass  = {cs.CV},
  doi           = {10.48550/arXiv.2405.10266}
}

@inproceedings{filhol_2020_lrecw,
    title = "Elicitation and Corpus of Spontaneous Sign Language Discourse Representation Diagrams",
    author = "Filhol, Michael",
    editor = "Efthimiou, Eleni  and
      Fotinea, Stavroula-Evita  and
      Hanke, Thomas  and
      Hochgesang, Julie A.  and
      Kristoffersen, Jette  and
      Mesch, Johanna",
    booktitle = "Proceedings of the LREC2020 9th Workshop on the Representation and Processing of Sign Languages: Sign Language Resources in the Service of the Language Community, Technological Challenges and Application Perspectives",
    month = may,
    year = "2020",
    address = "Marseille, France",
    publisher = "European Language Resources Association (ELRA)",
    url = "https://aclanthology.org/2020.signlang-1.9/",
    pages = "53--60",
    language = "eng",
    ISBN = "979-10-95546-54-2"
}

@article{pizzuto_2001_sll,
   author = "Antinoro Pizzuto, Elena and Pietrandrea, Paola",
   title = "The Notation of Signed Texts: Open Questions and Indications for Further Research",
   journal= "Sign Language \& Linguistics",
   year = "2001",
   volume = "4",
   number = "1-2",
   pages = "29-45",
   doi = "10.1075/sll.4.12.05piz",
   url = "https://www.jbe-platform.com/content/journals/10.1075/sll.4.12.05piz",
   publisher = "John Benjamins",
   issn = "1387-9316",
   type = "Journal Article",
  }

@misc{isldictionary_2021_islrtc,
  author       = {{Indian Sign Language Research and Training Centre (ISLRTC)}},
  title        = {Indian Sign Language Dictionary, 3rd Edition},
  year         = {2021},
  howpublished = {\url{https://divyangjan.depwd.gov.in/islrtc/}},
  note         = {Released 17 February 2021. ISLRTC is an autonomous institute under the Department of Empowerment of Persons with Disabilities (Divyangjan), Ministry of Social Justice and Empowerment, Government of India. Dataset listing: \url{https://data.gov.in/catalog/indian-sign-language-dictionary}}
}

@INPROCEEDINGS{videoswin_2022_cvpr,
  author={Liu, Ze and Ning, Jia and Cao, Yue and Wei, Yixuan and Zhang, Zheng and Lin, Stephen and Hu, Han},
  booktitle={2022 IEEE/CVF Conference on Computer Vision and Pattern Recognition (CVPR)},
  title={Video Swin Transformer},
  year={2022},
  publisher={IEEE},
  volume={},
  number={},
  pages={3192-3201},
  doi={10.1109/CVPR52688.2022.00320}}

@inproceedings{transpeller_2022_bmvc,
author    = {K R Prajwal and Hannah Bull and Liliane Momeni and Samuel Albanie and G{\"u}l Varol and Andrew Zisserman},
title     = {Weakly-supervised Fingerspelling Recognition in British Sign Language Videos},
booktitle = {33rd British Machine Vision Conference 2022, {BMVC} 2022, London, UK, November 21-24, 2022},
publisher = {{BMVA} Press},
year      = {2022},
url       = {https://bmvc2022.mpi-inf.mpg.de/0609.pdf}
}

@misc{bobsl_2021_arxiv,
      title={{BBC}-{Oxford} {British Sign Language} Dataset},
      author={Samuel Albanie and G{\"u}l Varol and Liliane Momeni and Hannah Bull and Triantafyllos Afouras and Himel Chowdhury and Neil Fox and Bencie Woll and Rob Cooper and Andrew McParland and Andrew Zisserman},
      year={2021},
      eprint={2111.03635},
      archivePrefix={arXiv},
      primaryClass={cs.CV},
      url={https://arxiv.org/abs/2111.03635},
      doi={10.48550/arXiv.2111.03635},
}

@inproceedings{cislr_2022_emnlp,
    title = "{CISLR}: Corpus for {I}ndian {S}ign {L}anguage Recognition",
    author = "Joshi, Abhinav  and
      Bhat, Ashwani  and
      S, Pradeep  and
      Gole, Priya  and
      Gupta, Shashwat  and
      Agarwal, Shreyansh  and
      Modi, Ashutosh",
    editor = "Goldberg, Yoav  and
      Kozareva, Zornitsa  and
      Zhang, Yue",
    booktitle = "Proceedings of the 2022 Conference on Empirical Methods in Natural Language Processing",
    month = dec,
    year = "2022",
    address = "Abu Dhabi, United Arab Emirates",
    publisher = "Association for Computational Linguistics",
    url = "https://aclanthology.org/2022.emnlp-main.707/",
    doi = "10.18653/v1/2022.emnlp-main.707",
    pages = "10357--10366"
}

@inproceedings{isltranslate_2023_acl,
    title = "{ISLT}ranslate: Dataset for Translating {I}ndian {S}ign {L}anguage",
    author = "Joshi, Abhinav  and
      Agrawal, Susmit  and
      Modi, Ashutosh",
    editor = "Rogers, Anna  and
      Boyd-Graber, Jordan  and
      Okazaki, Naoaki",
    booktitle = "Findings of the Association for Computational Linguistics: ACL 2023",
    month = jul,
    year = "2023",
    address = "Toronto, Canada",
    publisher = "Association for Computational Linguistics",
    url = "https://aclanthology.org/2023.findings-acl.665/",
    doi = "10.18653/v1/2023.findings-acl.665",
    pages = "10466--10475"
}

@inproceedings{isign_2024_acl,
    title = "i{S}ign: A Benchmark for {I}ndian {S}ign {L}anguage Processing",
    author = "Joshi, Abhinav  and
      Mohanty, Romit  and
      Kanakanti, Mounika  and
      Mangla, Andesha  and
      Choudhary, Sudeep  and
      Barbate, Monali  and
      Modi, Ashutosh",
    editor = "Ku, Lun-Wei  and
      Martins, Andre  and
      Srikumar, Vivek",
    booktitle = "Findings of the Association for Computational Linguistics: ACL 2024",
    month = aug,
    year = "2024",
    address = "Bangkok, Thailand",
    publisher = "Association for Computational Linguistics",
    url = "https://aclanthology.org/2024.findings-acl.643/",
    doi = "10.18653/v1/2024.findings-acl.643",
    pages = "10827--10844"
}

@inproceedings{islfingerspelling_2025_wslp,
    title = "Continuous Fingerspelling Dataset for {I}ndian {S}ign {L}anguage",
    author = "R, Kirandevraj  and
      Kurmi, Vinod K.  and
      Namboodiri, Vinay P.  and
      Jawahar, C.V.",
    editor = "Hasanuzzaman, Mohammed  and
      Quiroga, Facundo Manuel  and
      Modi, Ashutosh  and
      Kamila, Sabyasachi  and
      Artiaga, Keren  and
      Joshi, Abhinav  and
      Singh, Sanjeet",
    booktitle = "Proceedings of the Workshop on Sign Language Processing (WSLP)",
    month = dec,
    year = "2025",
    address = "IIT Bombay, Mumbai, India (Co-located with IJCNLP{--}AACL 2025)",
    publisher = "Association for Computational Linguistics",
    url = "https://aclanthology.org/2025.wslp-main.6/",
    doi = "10.18653/v1/2025.wslp-main.6",
    pages = "33--38",
    ISBN = "979-8-89176-304-3"
}

@inproceedings{johnny_2025_wslp,
    title = "Pose-Based Sign Language Spotting via an End-to-End Encoder Architecture",
    author = "Johnny, Samuel Ebimobowei  and
      Guda, Blessed  and
      Aaron, Emmanuel  and
      Gueye, Assane",
    editor = "Hasanuzzaman, Mohammed  and
      Quiroga, Facundo Manuel  and
      Modi, Ashutosh  and
      Kamila, Sabyasachi  and
      Artiaga, Keren  and
      Joshi, Abhinav  and
      Singh, Sanjeet",
    booktitle = "Proceedings of the Workshop on Sign Language Processing (WSLP)",
    month = dec,
    year = "2025",
    address = "IIT Bombay, Mumbai, India (Co-located with IJCNLP{--}AACL 2025)",
    publisher = "Association for Computational Linguistics",
    url = "https://aclanthology.org/2025.wslp-main.10/",
    doi = "10.18653/v1/2025.wslp-main.10",
    pages = "67--72",
    ISBN = "979-8-89176-304-3"
}

@inproceedings{halbout_2026_lrecw, series={LREC}, title={Learning to Spot Signs from Named Entities. A Study on French Sign Language}, ISSN={2522-2686}, url={http://dx.doi.org/10.63317/26i8n4zuyzyx}, DOI={10.63317/26i8n4zuyzyx}, booktitle={Proceedings of the LREC 2026 12th Workshop on the Representation and Processing of Sign Languages: Language in Motion}, publisher={European Language Resources Association (ELRA)}, author={Halbout, Julie and Braffort, Annelies and Gouiff{\`e}s, Mich{\`e}le and Fabre, Diandra and Lascar, Julie}, year={2026}, month=May, pages={203--211}, collection={LREC} }

@misc{signmatch_2026_arxiv,
      title={SignMatch: Matching Dictionary Signs to Continuous Sign Language Video},
      author={Ryan Wong and Youngjoon Jang and Liliane Momeni and G{\"u}l Varol and Andrew Zisserman},
      year={2026},
      eprint={2609.01886},
      archivePrefix={arXiv},
      primaryClass={cs.CV},
      url={https://arxiv.org/abs/2609.01886},
      doi={10.48550/arXiv.2609.01886},
}

@inproceedings{signrep_2025_iccv,
  title={SignRep: Enhancing Self-Supervised Sign Representations},
  url={http://dx.doi.org/10.1109/ICCV51701.2025.02117},
  DOI={10.1109/iccv51701.2025.02117},
  booktitle={2025 IEEE/CVF International Conference on Computer Vision (ICCV)},
  publisher={IEEE},
  author={Wong, Ryan and Camgoz, Necati Cihan and Bowden, Richard},
  year={2025},
  month=Oct,
  pages={22804--22814}
}

@inproceedings{jiang_2021_fg, title={Looking for the Signs: Identifying Isolated Sign Instances in Continuous Video Footage}, url={http://dx.doi.org/10.1109/fg52635.2021.9667037}, DOI={10.1109/fg52635.2021.9667037}, booktitle={2021 16th IEEE International Conference on Automatic Face and Gesture Recognition (FG 2021)}, publisher={IEEE}, author={Jiang, Tao and Camgoz, Necati Cihan and Bowden, Richard}, year={2021}, month=Dec, pages={1--8} }

@InProceedings{hsi3d_2022_eccvw,
author="Wong, Ryan
and Camg{\"o}z, Necati Cihan
and Bowden, Richard",
editor="Karlinsky, Leonid
and Michaeli, Tomer
and Nishino, Ko",
title="Hierarchical I3D for Sign Spotting",
booktitle="Computer Vision -- ECCV 2022 Workshops",
year="2023",
publisher="Springer Nature Switzerland",
address="Cham",
pages="243--255",
isbn="978-3-031-25085-9",
doi="10.1007/978-3-031-25085-9_14"
}

@misc{foundinembeddings_2025_arxiv,
      title={Lost in Translation, Found in Embeddings: Sign Language Translation and Alignment},
      author={Youngjoon Jang and Liliane Momeni and Zifan Jiang and Joon Son Chung and G{\"u}l Varol and Andrew Zisserman},
      year={2025},
      eprint={2512.08040},
      archivePrefix={arXiv},
      primaryClass={cs.CV},
      url={https://arxiv.org/abs/2512.08040},
      doi={10.48550/arXiv.2512.08040},
}

@inproceedings{youtubesl25_2025_iclr,
  author       = {Garrett Tanzer and
                  Biao Zhang},
  title        = {YouTube-SL-25: {A} Large-Scale, Open-Domain Multilingual Sign Language
                  Parallel Corpus},
  booktitle    = {The Thirteenth International Conference on Learning Representations,
                  {ICLR} 2025, Singapore, April 24-28, 2025},
  publisher    = {OpenReview.net},
  year         = {2025},
  url          = {https://openreview.net/forum?id=nFVsK3QLgs},
  bibsource    = {dblp computer science bibliography, https://dblp.org}
}

@inproceedings{youtubeasl_2023_neurips,
 author = {Uthus, Dave and Tanzer, Garrett and Georg, Manfred},
 booktitle = {Advances in Neural Information Processing Systems},
 doi = {10.52202/075280-1264},
 editor = {A. Oh and T. Naumann and A. Globerson and K. Saenko and M. Hardt and S. Levine},
 pages = {29029--29047},
 publisher = {Curran Associates, Inc.},
 title = {YouTube-ASL: A Large-Scale, Open-Domain American Sign Language-English Parallel Corpus},
 url = {https://proceedings.neurips.cc/paper_files/paper/2023/file/5c61452daca5f0c260e683b317d13a3f-Paper-Datasets_and_Benchmarks.pdf},
 volume = {36},
 year = {2023}
}

@inproceedings{readandattend_2021_cvpr, title={Read and Attend: Temporal Localisation in Sign Language Videos}, url={http://dx.doi.org/10.1109/cvpr46437.2021.01658}, DOI={10.1109/cvpr46437.2021.01658}, booktitle={2021 IEEE/CVF Conference on Computer Vision and Pattern Recognition (CVPR)}, publisher={IEEE}, author={Varol, Gul and Momeni, Liliane and Albanie, Samuel and Afouras, Triantafyllos and Zisserman, Andrew}, year={2021}, month=June, pages={16852--16861} }

@inproceedings{how2sign_2021_cvpr, title={How2Sign: A Large-scale Multimodal Dataset for Continuous American Sign Language}, url={http://dx.doi.org/10.1109/cvpr46437.2021.00276}, DOI={10.1109/cvpr46437.2021.00276}, booktitle={2021 IEEE/CVF Conference on Computer Vision and Pattern Recognition (CVPR)}, publisher={IEEE}, author={Duarte, Amanda and Palaskar, Shruti and Ventura, Lucas and Ghadiyaram, Deepti and DeHaan, Kenneth and Metze, Florian and Torres, Jordi and Giro-i-Nieto, Xavier}, year={2021}, month=June, pages={2734--2743} }

@inproceedings{csldaily_2021_cvpr, title={Improving Sign Language Translation with Monolingual Data by Sign Back-Translation}, url={http://dx.doi.org/10.1109/cvpr46437.2021.00137}, DOI={10.1109/cvpr46437.2021.00137}, booktitle={2021 IEEE/CVF Conference on Computer Vision and Pattern Recognition (CVPR)}, publisher={IEEE}, author={Zhou, Hao and Zhou, Wengang and Qi, Weizhen and Pu, Junfu and Li, Houqiang}, year={2021}, month=June, pages={1316--1325} }

@inproceedings{phoenix2014t_2018_cvpr, title={Neural Sign Language Translation}, url={http://dx.doi.org/10.1109/cvpr.2018.00812}, DOI={10.1109/cvpr.2018.00812}, booktitle={2018 IEEE/CVF Conference on Computer Vision and Pattern Recognition (CVPR)}, publisher={IEEE}, author={Camgoz, Necati Cihan and Hadfield, Simon and Koller, Oscar and Ney, Hermann and Bowden, Richard}, year={2018}, month=June, pages={7784--7793} }

@inproceedings{farhadi_2007_cvpr, title={Transfer Learning in Sign Language}, url={http://dx.doi.org/10.1109/cvpr.2007.383346}, DOI={10.1109/cvpr.2007.383346}, booktitle={2007 IEEE/CVF Conference on Computer Vision and Pattern Recognition (CVPR)}, publisher={IEEE}, author={Farhadi, Ali and Forsyth, David and White, Ryan}, year={2007}, month=June, pages={1--8} }

@inproceedings{buehler_2009_cvpr, title={Learning Sign Language by Watching TV (Using Weakly Aligned Subtitles)}, url={http://dx.doi.org/10.1109/cvpr.2009.5206523}, DOI={10.1109/cvpr.2009.5206523}, booktitle={2009 IEEE/CVF Conference on Computer Vision and Pattern Recognition (CVPR)}, publisher={IEEE}, author={Buehler, Patrick and Zisserman, Andrew and Everingham, Mark}, year={2009}, month=June, pages={2961--2968} }

@inproceedings{cooper_2009_cvpr, title={Learning Signs from Subtitles: A Weakly Supervised Approach to Sign Language Recognition}, url={http://dx.doi.org/10.1109/CVPR.2009.5206647}, DOI={10.1109/cvpr.2009.5206647}, booktitle={2009 IEEE/CVF Conference on Computer Vision and Pattern Recognition (CVPR)}, publisher={IEEE}, author={Cooper, Helen and Bowden, Richard}, year={2009}, month=June, pages={2568--2574} }

@inproceedings{ong_2014_cvpr,
  title={Sign Spotting Using Hierarchical Sequential Patterns with Temporal Intervals},
  url={http://dx.doi.org/10.1109/cvpr.2014.248},
  DOI={10.1109/cvpr.2014.248},
  booktitle={2014 IEEE/CVF Conference on Computer Vision and Pattern Recognition (CVPR)},
  publisher={IEEE},
  author={Ong, Eng-Jon and Koller, Oscar and Pugeault, Nicolas and Bowden, Richard},
  year={2014},
  month=June,
  pages={1931--1938}
}

@article{salton_1990_jasis,
author = {Salton, Gerard and Buckley, Chris},
title = {Improving Retrieval Performance by Relevance Feedback},
journal = {Journal of the American Society for Information Science},
volume = {41},
number = {4},
pages = {288-297},
doi = {https://doi.org/10.1002/(SICI)1097-4571(199006)41:4<288::AID-ASI8>3.0.CO;2-H},
url = {https://asistdl.onlinelibrary.wiley.com/doi/abs/10.1002/%28SICI%291097-4571%28199006%2941%3A4%3C288%3A%3AAID-ASI8%3E3.0.CO%3B2-H},
eprint = {https://asistdl.onlinelibrary.wiley.com/doi/pdf/10.1002/%28SICI%291097-4571%28199006%2941%3A4%3C288%3A%3AAID-ASI8%3E3.0.CO%3B2-H},
year = {1990}
}

@inproceedings{buckley_1994_trec,
    author = {Chris Buckley and Gerard Salton and James Allan and Amit Singhal},
    editor = {Donna K. Harman},
    title = {Automatic Query Expansion Using {SMART:} {TREC} 3},
    booktitle = {Proceedings of The Third Text REtrieval Conference, {TREC} 1994, Gaithersburg, Maryland, USA, November 2-4, 1994},
    series = {{NIST} Special Publication},
    volume = {500-225},
    pages = {69--80},
    publisher = {National Institute of Standards and Technology {(NIST)}},
    year = {1994},
    url = {http://trec.nist.gov/pubs/trec3/papers/cornell.new.ps.gz},
    bibsource = {dblp computer science bibliography, https://dblp.org},
    doi = {10.6028/NIST.SP.500-225.routing-cornell}
}

@inproceedings{query2doc_2023_emnlp,
    title = "{Q}uery2doc: Query Expansion with Large Language Models",
    author = "Wang, Liang  and
      Yang, Nan  and
      Wei, Furu",
    editor = "Bouamor, Houda  and
      Pino, Juan  and
      Bali, Kalika",
    booktitle = "Proceedings of the 2023 Conference on Empirical Methods in Natural Language Processing",
    month = dec,
    year = "2023",
    address = "Singapore",
    publisher = "Association for Computational Linguistics",
    url = "https://aclanthology.org/2023.emnlp-main.585/",
    doi = "10.18653/v1/2023.emnlp-main.585",
    pages = "9414--9423"
}

@INPROCEEDINGS{lin_2013_iccv,
  author={Lin, Yen-Liang and Huang, Cheng-Yu and Wang, Hao-Jeng and Hsu, Winston},
  booktitle={2013 IEEE/CVF International Conference on Computer Vision (ICCV)},
  title={3D Sub-query Expansion for Improving Sketch-Based Multi-view Image Retrieval},
  year={2013},
  publisher={IEEE},
  volume={},
  number={},
  pages={3495-3502},
  doi={10.1109/ICCV.2013.434}}

@INPROCEEDINGS{pintus_2015_digitalheritage,
  author={Pintus, Ruggero and Yang, Ying and Gobbetti, Enrico and Rushmeier, Holly},
  booktitle={2015 Digital Heritage},
  title={An Automatic Word-Spotting Framework for Medieval Manuscripts},
  year={2015},
  volume={2},
  number={},
  pages={5-12},
  doi={10.1109/DigitalHeritage.2015.7419446}}

@inproceedings{totalrecall_2007_iccv, title={Total Recall: Automatic Query Expansion with a Generative Feature Model for Object Retrieval}, url={http://dx.doi.org/10.1109/iccv.2007.4408891}, DOI={10.1109/iccv.2007.4408891}, booktitle={2007 IEEE/CVF International Conference on Computer Vision (ICCV)}, publisher={IEEE}, author={Chum, Ondrej and Philbin, James and Sivic, Josef and Isard, Michael and Zisserman, Andrew}, year={2007}, pages={1--8} }

@inproceedings{totalrecall2_2011_cvpr, title={Total Recall II: Query Expansion Revisited}, url={http://dx.doi.org/10.1109/cvpr.2011.5995601}, DOI={10.1109/cvpr.2011.5995601}, booktitle={2011 IEEE/CVF Conference on Computer Vision and Pattern Recognition (CVPR)}, publisher={IEEE}, author={Chum, Ondrej and Mikulik, Andrej and Perdoch, Michal and Matas, Jiri}, year={2011}, month=June, pages={889--896} }

@inproceedings{arandjelovic_2012_cvpr, title={Three Things Everyone Should Know to Improve Object Retrieval}, url={http://dx.doi.org/10.1109/cvpr.2012.6248018}, DOI={10.1109/cvpr.2012.6248018}, booktitle={2012 IEEE/CVF Conference on Computer Vision and Pattern Recognition (CVPR)}, publisher={IEEE}, author={Arandjelovic, R. and Zisserman, A.}, year={2012}, month=June, pages={2911--2918} }

@article{radenovic_2019_tpami, title={Fine-Tuning CNN Image Retrieval with No Human Annotation}, volume={41}, ISSN={1939-3539}, url={http://dx.doi.org/10.1109/tpami.2018.2846566}, DOI={10.1109/tpami.2018.2846566}, number={7}, journal={IEEE Transactions on Pattern Analysis and Machine Intelligence}, publisher={Institute of Electrical and Electronics Engineers (IEEE)}, author={Radenovic, Filip and Tolias, Giorgos and Chum, Ondrej}, year={2019}, month=July, pages={1655--1668} }

@inproceedings{foundincontext_2025_cvpr, title={Lost in Translation, Found in Context: Sign Language Translation with Contextual Cues}, url={http://dx.doi.org/10.1109/cvpr52734.2025.00817}, DOI={10.1109/cvpr52734.2025.00817}, booktitle={2025 IEEE/CVF Conference on Computer Vision and Pattern Recognition (CVPR)}, publisher={IEEE}, author={Jang, Youngjoon and Raajesh, Haran and Momeni, Liliane and Varol, G{\"u}l and Zisserman, Andrew}, year={2025}, month=June, pages={8742--8752} }

@inproceedings{wlasl_2020_wacv, title={Word-level Deep Sign Language Recognition from Video: A New Large-scale Dataset and Methods Comparison}, url={http://dx.doi.org/10.1109/wacv45572.2020.9093512}, DOI={10.1109/wacv45572.2020.9093512}, booktitle={2020 IEEE Winter Conference on Applications of Computer Vision (WACV)}, publisher={IEEE}, author={Li, Dongxu and Opazo, Cristian Rodriguez and Yu, Xin and Li, Hongdong}, year={2020}, month=Mar, pages={1448--1458} }

@inbook{bsl1k_2020_eccv, title={BSL-1K: Scaling Up Co-articulated Sign Language Recognition Using Mouthing Cues}, ISBN={9783030586218}, ISSN={1611-3349}, url={http://dx.doi.org/10.1007/978-3-030-58621-8_3}, DOI={10.1007/978-3-030-58621-8_3}, booktitle={Computer Vision -- ECCV 2020}, publisher={Springer International Publishing}, author={Albanie, Samuel and Varol, G{\"u}l and Momeni, Liliane and Afouras, Triantafyllos and Chung, Joon Son and Fox, Neil and Zisserman, Andrew}, year={2020}, pages={35--53} }

@inbook{momeni_2022_eccv, title={Automatic Dense Annotation of Large-Vocabulary Sign Language Videos}, ISBN={9783031198335}, ISSN={1611-3349}, url={http://dx.doi.org/10.1007/978-3-031-19833-5_39}, DOI={10.1007/978-3-031-19833-5_39}, booktitle={Computer Vision -- ECCV 2022}, publisher={Springer Nature Switzerland}, author={Momeni, Liliane and Bull, Hannah and Prajwal, K. R. and Albanie, Samuel and Varol, G{\"u}l and Zisserman, Andrew}, year={2022}, pages={671--690} }

@inbook{pfister_2014_eccv, title={Domain-Adaptive Discriminative One-Shot Learning of Gestures}, ISBN={9783319105994}, ISSN={1611-3349}, url={http://dx.doi.org/10.1007/978-3-319-10599-4_52}, DOI={10.1007/978-3-319-10599-4_52}, booktitle={Computer Vision -- ECCV 2014}, publisher={Springer International Publishing}, author={Pfister, Tomas and Charles, James and Zisserman, Andrew}, year={2014}, pages={814--829} }

@inbook{signspottingchallenge_2022_eccvw, title={ECCV 2022 Sign Spotting Challenge: Dataset, Design and Results}, ISBN={9783031250859}, ISSN={1611-3349}, url={http://dx.doi.org/10.1007/978-3-031-25085-9_13}, DOI={10.1007/978-3-031-25085-9_13}, booktitle={Computer Vision -- ECCV 2022 Workshops}, publisher={Springer Nature Switzerland}, author={V{\'a}zquez Enr{\'\i}quez, Manuel and Castro, Jos{\'e} L. Alba and Fernandez, Laura Docio and Jacques Junior, Julio C. S. and Escalera, Sergio}, year={2023}, pages={225--242} }

@inbook{wang_2022_eccv, title={Multi-query Video Retrieval}, ISBN={9783031197819}, ISSN={1611-3349}, url={http://dx.doi.org/10.1007/978-3-031-19781-9_14}, DOI={10.1007/978-3-031-19781-9_14}, booktitle={Computer Vision -- ECCV 2022}, publisher={Springer Nature Switzerland}, author={Wang, Zeyu and Wu, Yu and Narasimhan, Karthik and Russakovsky, Olga}, year={2022}, pages={233--249} }

@article{varol_2022_ijcv, title={Scaling Up Sign Spotting Through Sign Language Dictionaries}, volume={130}, ISSN={1573-1405}, url={http://dx.doi.org/10.1007/s11263-022-01589-6}, DOI={10.1007/s11263-022-01589-6}, number={6}, journal={International Journal of Computer Vision}, publisher={Springer Science and Business Media LLC}, author={Varol, G{\"u}l and Momeni, Liliane and Albanie, Samuel and Afouras, Triantafyllos and Zisserman, Andrew}, year={2022}, month=Apr, pages={1416--1439} }

@article{ishnews_2026_scirep, title={End-to-End Sentence-Level Indian Sign Language Translation with ISH-NEWS Dataset and Transformer Model}, ISSN={2045-2322}, url={http://dx.doi.org/10.1038/s41598-026-60893-0}, DOI={10.1038/s41598-026-60893-0}, journal={Scientific Reports}, publisher={Springer Science and Business Media LLC}, author={Damdoo, Rina and Kumar, Praveen and Gogoi, Rahul}, year={2026}, month=July }

@inbook{wrl_2020_accv, title={Watch, Read and Lookup: Learning to Spot Signs from Multiple Supervisors}, ISBN={9783030695446}, ISSN={1611-3349}, url={http://dx.doi.org/10.1007/978-3-030-69544-6_18}, DOI={10.1007/978-3-030-69544-6_18}, booktitle={Computer Vision -- ACCV 2020}, publisher={Springer International Publishing}, author={Momeni, Liliane and Varol, G{\"u}l and Albanie, Samuel and Afouras, Triantafyllos and Zisserman, Andrew}, year={2021}, pages={291--308} }

@inproceedings{pfister_2013_bmvc,
  author       = {Tomas Pfister and
                  James Charles and
                  Andrew Zisserman},
  editor       = {Tilo Burghardt and
                  Dima Damen and
                  Walterio W. Mayol{-}Cuevas and
                  Majid Mirmehdi},
  title        = {Large-scale Learning of Sign Language by Watching {TV} (Using Co-occurrences)},
  booktitle    = {24th British Machine Vision Conference, {BMVC} 2013, Bristol, UK, September
                  9-13, 2013},
  publisher    = {{BMVA} Press},
  year         = {2013},
  url          = {https://doi.org/10.5244/C.27.20},
  doi          = {10.5244/C.27.20},
  bibsource    = {dblp computer science bibliography, https://dblp.org}
}

@misc{islcsltr_2021_mendeley,
  doi = {10.17632/KCMPDXKY7P.1},
  url = {https://data.mendeley.com/datasets/kcmpdxky7p/1},
  author = {R, Elakkiya and B, Natarajan},
  title = {ISL-CSLTR: Indian Sign Language Dataset for Continuous Sign Language Translation and Recognition},
  publisher = {Mendeley},
  year = {2021}
}

@inproceedings{msasl_2019_bmvc,
  author       = {Hamid Reza Vaezi Joze and
                  Oscar Koller},
  title        = {{MS-ASL:} {A} Large-Scale Data Set and Benchmark for Understanding
                  American Sign Language},
  booktitle    = {30th British Machine Vision Conference 2019, {BMVC} 2019, Cardiff,
                  UK, September 9-12, 2019},
  eid          = {100},
  publisher    = {{BMVA} Press},
  year         = {2019},
  url          = {https://bmvc2019.org/wp-content/uploads/papers/0254-paper.pdf},
  bibsource    = {dblp computer science bibliography, https://dblp.org}
}

@inproceedings{aslcitizen_2023_neurips,
 author = {Desai, Aashaka and Berger, Lauren and Minakov, Fyodor and Milano, Nessa and Singh, Chinmay and Pumphrey, Kriston and Ladner, Richard and Daum\'{e} III, Hal and Lu, Alex X and Caselli, Naomi and Bragg, Danielle},
 booktitle = {Advances in Neural Information Processing Systems},
 doi = {10.52202/075280-3360},
 editor = {A. Oh and T. Naumann and A. Globerson and K. Saenko and M. Hardt and S. Levine},
 pages = {76893--76907},
 publisher = {Curran Associates, Inc.},
 title = {ASL Citizen: A Community-Sourced Dataset for Advancing Isolated Sign Language Recognition},
 url = {https://proceedings.neurips.cc/paper_files/paper/2023/file/f29cf8f8b4996a4a453ef366cf496354-Paper-Datasets_and_Benchmarks.pdf},
 volume = {36},
 year = {2023}
}

@inproceedings{asllvd_2008_cvprw, title={The American Sign Language Lexicon Video Dataset}, url={http://dx.doi.org/10.1109/cvprw.2008.4563181}, DOI={10.1109/cvprw.2008.4563181}, booktitle={2008 IEEE Computer Society Conference on Computer Vision and Pattern Recognition Workshops}, publisher={IEEE}, author={Athitsos, Vassilis and Neidle, Carol and Sclaroff, Stan and Nash, Joan and Stefan, Alexandra and Quan Yuan and Thangali, Ashwin}, year={2008}, month=June, pages={1--8} }

@article{phoenix2014_2015_cviu, title={Continuous Sign Language Recognition: Towards Large Vocabulary Statistical Recognition Systems Handling Multiple Signers}, volume={141}, ISSN={1077-3142}, url={http://dx.doi.org/10.1016/j.cviu.2015.09.013}, DOI={10.1016/j.cviu.2015.09.013}, journal={Computer Vision and Image Understanding}, publisher={Elsevier BV}, author={Koller, Oscar and Forster, Jens and Ney, Hermann}, year={2015}, month=Dec, pages={108--125} }

@book{sinha_2018_gallaudet,
 ISBN = {9781944838089},
 URL = {http://www.jstor.org/stable/j.ctv2rcnfqg},
 doi = {10.2307/j.ctv2rcnfqg},
 author = {Samar Sinha},
 publisher = {Gallaudet University Press},
 title = {Indian Sign Language: A Linguistic Analysis of Its Grammar},
 urldate = {2026-10-11},
 year = {2018}
}

@book{zeshan_2000_benjamins, title={Sign Language in Indo-Pakistan: A Description of a Signed Language}, ISBN={9789027298522}, url={http://dx.doi.org/10.1075/z.101}, DOI={10.1075/z.101}, publisher={John Benjamins Publishing Company}, author={Zeshan, Ulrike}, year={2000}, month=Aug }

@inproceedings{desai_2024_signlang,
    title = "Systemic Biases in Sign Language {AI} Research: A Deaf-Led Call to Reevaluate Research Agendas",
    author = "Desai, Aashaka  and
      De Meulder, Maartje  and
      Hochgesang, Julie A.  and
      Kocab, Annemarie  and
      Lu, Alex X.",
    editor = "Efthimiou, Eleni  and
      Fotinea, Stavroula-Evita  and
      Hanke, Thomas  and
      Hochgesang, Julie A.  and
      Mesch, Johanna  and
      Schulder, Marc",
    booktitle = "Proceedings of the {LREC}-{COLING} 2024 11th Workshop on the Representation and Processing of Sign Languages: Evaluation of Sign Language Resources",
    month = may,
    year = "2024",
    address = "Torino, Italia",
    publisher = "ELRA and ICCL",
    url = "https://aclanthology.org/2024.signlang-1.6/",
    doi = "10.63317/4qt6t64rxwd2",
    pages = "54--65"
}

@misc{ishnews_2026_web,
  title = {{ISH} News},
  author = {{India Signing Hands (ISH)}},
  howpublished = {\url{https://indiasigninghands.com/projects/ishnews/}},
  note = {Accessed 2026-10-13}
}

@inproceedings{sbert_2019_emnlp,
    title = "Sentence-{BERT}: Sentence Embeddings Using {S}iamese {BERT}-Networks",
    author = "Reimers, Nils  and
      Gurevych, Iryna",
    editor = "Inui, Kentaro  and
      Jiang, Jing  and
      Ng, Vincent  and
      Wan, Xiaojun",
    booktitle = "Proceedings of the 2019 Conference on Empirical Methods in Natural Language Processing and the 9th International Joint Conference on Natural Language Processing ({EMNLP}-{IJCNLP})",
    month = nov,
    year = "2019",
    address = "Hong Kong, China",
    publisher = "Association for Computational Linguistics",
    url = "https://aclanthology.org/D19-1410/",
    doi = "10.18653/v1/D19-1410",
    pages = "3982--3992"
}

@misc{rtmpose_2023_arxiv,
      title={RTMPose: Real-Time Multi-Person Pose Estimation Based on MMPose},
      author={Tao Jiang and Peng Lu and Li Zhang and Ningsheng Ma and Rui Han and Chengqi Lyu and Yining Li and Kai Chen},
      year={2023},
      eprint={2303.07399},
      archivePrefix={arXiv},
      primaryClass={cs.CV},
      url={https://arxiv.org/abs/2303.07399},
      doi={10.48550/arXiv.2303.07399},
}

@inproceedings{adam_2015_iclr,
  author       = {Diederik P. Kingma and
                  Jimmy Ba},
  editor       = {Yoshua Bengio and
                  Yann LeCun},
  title        = {Adam: {A} Method for Stochastic Optimization},
  booktitle    = {The Third International Conference on Learning Representations, {ICLR} 2015,
                  San Diego, CA, USA, May 7-9, 2015, Conference Track Proceedings},
  year         = {2015},
  url          = {https://doi.org/10.48550/arXiv.1412.6980},
  doi          = {10.48550/ARXIV.1412.6980},
  bibsource    = {dblp computer science bibliography, https://dblp.org}
}

@INPROCEEDINGS{sincan_2023_iccvw,
  author={Sincan, Ozge Mercanoglu and Camgoz, Necati Cihan and Bowden, Richard},
  booktitle={2023 IEEE/CVF International Conference on Computer Vision Workshops (ICCVW)},
  title={Is Context All You Need? Scaling Neural Sign Language Translation to Large Domains of Discourse},
  year={2023},
  volume={},
  number={},
  pages={1947-1957},
  doi={10.1109/ICCVW60793.2023.00210}}

@Article{text2sign_2020_ijcv,
author="Stoll, Stephanie
and Camgoz, Necati Cihan
and Hadfield, Simon
and Bowden, Richard",
title="Text2Sign: Towards Sign Language Production Using Neural Machine Translation and Generative Adversarial Networks",
journal="International Journal of Computer Vision",
year="2020",
month="Apr",
day="01",
volume="128",
number="4",
pages="891--908",
issn="1573-1405",
doi="10.1007/s11263-019-01281-2",
url="https://doi.org/10.1007/s11263-019-01281-2"
}

@inproceedings{progressivetransformers_2020_eccv,
author = {Saunders, Ben and Camgoz, Necati Cihan and Bowden, Richard},
title = {Progressive Transformers for End-to-End Sign Language Production},
year = {2020},
isbn = {978-3-030-58620-1},
publisher = {Springer-Verlag},
address = {Berlin, Heidelberg},
url = {https://doi.org/10.1007/978-3-030-58621-8_40},
doi = {10.1007/978-3-030-58621-8_40},
booktitle = {Computer Vision -- ECCV 2020: 16th European Conference, Glasgow, UK, August 23--28, 2020, Proceedings, Part XI},
pages = {687--705},
numpages = {19}
}

@inproceedings{
pggslt_2025_neurips,
title={Bridging Sign and Spoken Languages: Pseudo Gloss Generation for Sign Language Translation},
author={Jianyuan Guo and Peike Li and Trevor Cohn},
booktitle={The Thirty-ninth Annual Conference on Neural Information Processing Systems},
year={2025},
url={https://openreview.net/forum?id=p6Huickfj7},
doi={10.52202/085713-2598}
}

@InProceedings{whisper_2023_icml,
  title = 	 {Robust Speech Recognition via Large-Scale Weak Supervision},
  author =       {Radford, Alec and Kim, Jong Wook and Xu, Tao and Brockman, Greg and McLeavey, Christine and Sutskever, Ilya},
  booktitle = 	 {Proceedings of the 40th International Conference on Machine Learning},
  pages = 	 {28492--28518},
  year = 	 {2023},
  editor = 	 {Krause, Andreas and Brunskill, Emma and Cho, Kyunghyun and Engelhardt, Barbara and Sabato, Sivan and Scarlett, Jonathan},
  volume = 	 {202},
  series = 	 {Proceedings of Machine Learning Research},
  month = 	 {23--29 Jul},
  publisher =    {PMLR},
  url = 	 {https://proceedings.mlr.press/v202/radford23a.html},
  doi = 	 {10.48550/arXiv.2212.04356}
}

@inproceedings{johnston_2008_paclic,
    title = "From Archive to Corpus: Transcription and Annotation in the Creation of Signed Language Corpora",
    author = "Johnston, Trevor",
    editor = "Roxas, Rachel Edita O.",
    booktitle = "Proceedings of the 22nd Pacific {A}sia Conference on Language, Information and Computation",
    month = nov,
    year = "2008",
    address = "The University of the Philippines Visayas Cebu College, Cebu City, Philippines",
    publisher = "De La Salle University, Manila, Philippines",
    url = "https://aclanthology.org/Y08-1002/",
    pages = "16--29"
}

@inproceedings{via_2019_acmmm,
author = {Dutta, Abhishek and Zisserman, Andrew},
title = {The VIA Annotation Software for Images, Audio and Video},
year = {2019},
isbn = {9781450368896},
publisher = {Association for Computing Machinery},
address = {New York, NY, USA},
url = {https://doi.org/10.1145/3343031.3350535},
doi = {10.1145/3343031.3350535},
booktitle = {Proceedings of the 27th ACM International Conference on Multimedia},
pages = {2276--2279},
numpages = {4},
location = {Nice, France},
series = {MM '19}
}
